%% file: main.tex
\documentclass{article}

\usepackage[preprint,nonatbib]{neurips_2026}
\makeatletter\renewcommand{\@notice}{}\makeatother

\usepackage[utf8]{inputenc}
\usepackage[T1]{fontenc}
\usepackage{amsmath}
\usepackage{amsfonts}
\usepackage{booktabs}
\usepackage{microtype}
\usepackage{graphicx}
\graphicspath{{main_images/}{si_images/}}
\usepackage{xcolor}
\usepackage{xurl} %
\usepackage{etoolbox} %
\usepackage{adjustbox}
\usepackage{placeins} %
\usepackage[super,sort&compress,comma]{natbib}
\usepackage{hyperref}
\usepackage{doi}

\title{Chemical Knowledge Distilled from Language Models Improves Environmental Biodegradability Prediction of Small Molecules}

\author{
  Maarten R.~Dobbelaere\textsuperscript{1,2,*}, Istvan Lengyel\textsuperscript{1,3}, Christian V.~Stevens\textsuperscript{4}\\
  \bf Klaus K\"ummerer\textsuperscript{5}, Philippe Schwaller\textsuperscript{2,6}, Kevin M.~Van Geem\textsuperscript{1,*}\\[0.8ex]
  \normalfont
  \textsuperscript{1}Laboratory for Chemical Technology, Ghent University, Belgium\\
  \textsuperscript{2}Laboratory of Artificial Chemical Intelligence, EPFL, Switzerland\\
  \textsuperscript{3}ChemInsights LLC, Delaware, USA\\
  \textsuperscript{4}SynBioC Research Group, Ghent University, Belgium\\
  \textsuperscript{5}Professorship of Sustainable Chemistry and Material Resources,\\ Leuphana University L\"uneburg, Germany\\
  \textsuperscript{6}NCCR Catalysis, EPFL, Switzerland\\[0.8ex]
  \textsuperscript{*}\texttt{\{mrodobbe.Dobbelaere,Kevin.VanGeem\}@UGent.be}
}

\date{}

\hypersetup{
  pdftitle={Chemical Knowledge Distilled from Language Models Improves Environmental Biodegradability Prediction of Small Molecules},
  pdfauthor={Maarten R. Dobbelaere, Istvan Lengyel, Christian V. Stevens, Klaus K\"ummerer, Philippe Schwaller, Kevin M. Van Geem},
}

\begin{document}

\maketitle

\input{body}

\bibliographystyle{unsrtnat-etal}
\bibliography{references}

\input{si}

\end{document}

%% file: body.tex
\begin{abstract}
Pharmaceuticals that persist in the environment can harm aquatic and terrestrial life and promote antimicrobial resistance.
Designing them to degrade in the environment requires an estimate of biodegradability before synthesis.
However, existing in silico tools are not accurate enough.
Here, we show that the chemical knowledge of large language models (LLMs) can be transferred into a graph neural network that predicts ready biodegradability in the closed-bottle test (OECD 301D) from molecular structure alone.
The network learns to reproduce LLM-written descriptions of 115,000 molecules and is fine-tuned on closed-bottle data of 623 compounds.
In cross-validation, the distilled model ranked compounds as well as an LLM prompted directly, with about a third of its false positives.
On unseen scaffolds, it recognized 51\% of the readily biodegradable compounds, against 37\% for a network trained without the descriptions.
Of 50 pharmaceuticals excluded from training, it classified 76\% correctly, including 14 of the 15 it predicted readily biodegradable, and 88\% of the 16 that passed three reliability checks.
Among 2.66 million screened molecules, 1.8\% were predicted readily biodegradable, and only 1.3\% resembled a training compound.
With its reliability checks and a biodegradability atlas, the model can help prioritize candidates for testing in Safe and Sustainable by Design.
\end{abstract}

\section{Introduction}

\input{introduction}

\FloatBarrier
\section{Data and Methods}

\subsection{Data}

Ready-biodegradability labels were taken from the closed-bottle test (OECD 301D) dataset of Leuphana University,\cite{olsson_experimental_2024} which reports the biochemical oxygen demand of each compound as a fraction of its theoretical oxygen demand (ThOD) after 28 days.
All measurements were made in the same laboratory.
Compounds that reached at least 60\% of ThOD, the pass level of OECD 301,\cite{oecd_test_1992} were labeled readily biodegradable (RB), and all others were not readily biodegradable (NRB).
Structures were standardized with RDKit\cite{landrum_rdkit_2024} by removing counter-ions, so that salts and ionic liquids are represented by their charged parent structure, and converting each compound to a canonical isomeric SMILES that preserves stereochemistry.
Entries for which no valid molecule could be generated were removed.
Of 715 entries, 629 unique compounds remained after deduplication by canonical SMILES, of which 135 (21.5\%) are RB.
No conflicting labels were found among duplicates.
Six molecules exceed the 120-bond limit of Chemperium\cite{dobbelaere_geometric_2024} and were excluded from model comparisons, leaving a set of 623 compounds (134 RB, 489 NRB) for cross-validation, which served as the internal validation.
The final model was trained on 595 of these compounds (116 RB), after removal of the 28 that also occur in the external panel, the 50 APIs of Groth et al.\cite{groth_predicting_2026} that were set aside for external validation.

The compounds were divided into five folds in two ways.
Random folds were stratified by class.
Scaffold folds were built from Bemis--Murcko scaffolds,\cite{bemis_properties_1996} so that no scaffold occurs in both the training and the test portion of a fold.
Without the six molecules that exceed the bond limit, the test folds contain 123--126 compounds with 26--27 RB compounds under random splits, and 91--208 compounds with 14--61 RB compounds under scaffold splits.
All models were trained and evaluated on the same folds.

Other datasets had separate roles (Table~S1).
For distillation, we used 115,000 molecules from ChEMBL~36,\cite{zdrazil_chembl_2024} drawn at random from a pool of 150,000 molecules.
No compound of the closed-bottle set or of the external panel is in this set, as checked by canonical SMILES without stereochemistry and by canonical tautomer.
The transfer-learned MPNN and the graph branch of the multimodal models were pretrained on 1,847 compounds with binary MITI-I ready-biodegradability labels,\cite{yin_prediction_2023} from which all closed-bottle compounds had been removed.
The MITI-I test (OECD 301C) is a different ready-biodegradability test with a larger public dataset, so its labels served only as a related endpoint for pretraining and never as closed-bottle labels.
The 50 APIs of Groth et al.\cite{groth_predicting_2026} formed the external panel, and 2.66 million entries from COCONUT, ChEMBL, and Enamine REAL were screened.

\subsection{Model Architecture}

\paragraph{Fingerprint baseline.}
The Morgan+RF baseline combines extended-connectivity fingerprints (radius 2, 2,048 bits)\cite{rogers_extended-connectivity_2010} with a scikit-learn random forest classifier,\cite{breiman_random_2001} averaged over five seeds.

\paragraph{Directed message-passing neural network.}
The core graph encoder is a directed message-passing neural network (D-MPNN)\cite{yang_analyzing_2019} implemented in Chemperium,\cite{dobbelaere_geometric_2024} in which messages are passed along directed bonds for a tunable number of steps, after which atom representations are mean-pooled into a molecular embedding and fed to a feed-forward classification head.
All architecture hyperparameters were tuned per fold (Tables~S5--S7).
For MPNN transfer learning, the same D-MPNN architecture was pretrained on the MITI-I set, and a PyTorch feed-forward network implemented in Chemperium was trained on its frozen 256-dimensional readout embeddings.
All Chemperium models were trained with a binary cross-entropy loss in which the RB class is weighted by the ratio of NRB to RB compounds in the training data.
Unless stated otherwise, the models were trained with three random seeds.

\paragraph{CheMeleon.}
The CheMeleon baseline uses the pretrained D-MPNN foundation model of Burns et al.,\cite{burns_deep_2026} implemented in Chemprop,\cite{heid_chemprop_2024} whose message-passing weights were loaded and optionally frozen for an initial number of epochs before end-to-end fine-tuning with a binary classification head.
Five seeds were averaged per fold.

\paragraph{LLM-generated descriptions.}
For each compound, an LLM wrote a description of three to five sentences of the structural and electronic features most relevant to ``OECD 301D closed-bottle biodegradability''.
The prompt asked for functional groups and their known influence on the property, for electronic, steric, and geometric effects, for intramolecular interactions, and for molecular size, shape, and polarity.
Measured labels were never included in a prompt.
The descriptions for the distilled model were written by Gemini~4 Argon from the SMILES string.
For the text-only and multimodal models, Gemini~4 Argon and Claude Opus~5 described the closed-bottle compounds from the SMILES string, the InChI, or both, and the descriptions were embedded with MiniLM,\cite{wang_minilm_2020} E5-large,\cite{wang_text_2022} or MatSciBERT.\cite{gupta_matscibert_2022}
The LLM-text embedding model is a feed-forward network trained on the embedding of a description.
The prompts, model versions, and settings are given in Section~S3 of the Supporting Information.

\paragraph{Zero-shot LLM.}
For the zero-shot LLM, Gemini~4 Argon received the SMILES string of each compound and returned its probability that the compound is readily biodegradable.
The system prompt described the conditions and the pass criterion of the closed-bottle test and listed general principles that relate molecular structure to biodegradability.
We did not train or fine-tune the LLM on the closed-bottle data, although we cannot exclude that published test results were part of its own training data.
To capture the variation between runs, the predictions were generated four times.
Cross-validation results are averages over the four runs, whereas the external panel was scored with the first run.
The prompt is given in Section~S3 of the Supporting Information.

\paragraph{Multimodal fusion.}
The multimodal models combine a graph and a text representation of the same compound.
The graph representation is the readout of the D-MPNN pretrained on the MITI-I set, and the text representation is the embedding of the description.
The two are either concatenated or combined by cross-attention,\cite{vaswani_attention_2017} and a feed-forward network predicts the label from the result.
We evaluated 36 combinations of the two LLMs, the three inputs, the three text encoders, and the two fusion methods, each with one seed.
For the comparison with the other models, we selected the text-only and the multimodal model with the highest AUC on out-of-fold predictions of the training data, among the models that use Gemini~4 Argon descriptions.
Both use descriptions generated from the SMILES string and the InChI and the E5-large encoder, and the multimodal model uses concatenation.
The layer sizes and search spaces are given in Section~S4 of the Supporting Information.

\paragraph{Text-distilled model.}
The distilled model is trained in two steps (Figure~\ref{fig:overview}C).
In the first step, a D-MPNN learns to predict the embedding of the description of a molecule from its molecular graph.
The descriptions of the 115,000 ChEMBL molecules were written by Gemini~4 Argon and embedded with Qwen3-Embedding-4B,\cite{zhang_qwen3_2025} which was selected as the text encoder because it gave the highest out-of-fold AUC on the training data among the three encoders tested (Table~S2).
In the second step, the output layer is replaced by a single unit, the message-passing layers are frozen, and the remaining layers are trained on the closed-bottle labels.
The prediction is the mean of ten networks and requires only the molecular structure.
The architecture, the loss, and the training settings are given in Section~S2 of the Supporting Information.
In classical knowledge distillation, a student is trained on the softened outputs of a teacher.\cite{hinton_distilling_2015}
Here, the network learns to reproduce the text representation of the descriptions, and the labels are used only in the second step.

\paragraph{Hyperparameter optimization.}
The hyperparameters of the comparison models were selected separately for each fold with Optuna\cite{akiba_optuna_2019} by cross-validation within the training portion, so that test compounds did not influence them.
The distilled model was not tuned on the closed-bottle data, as described above.
The Chemperium models were trained as ensembles of ten networks, in which each network holds out a different tenth of the training portion for early stopping.
The search spaces, the numbers of trials, and the selected values are listed in Tables~S5--S7.

\subsection{Validation}

Performance was estimated by fivefold cross-validation under both splitting schemes.
We report the Matthews correlation coefficient (MCC),\cite{chicco_advantages_2020} which summarizes the confusion matrix in a single value between $-1$ and $+1$ and remains informative when the classes are imbalanced, and the area under the receiver operating characteristic curve (AUC), which measures how well a model ranks the compounds independently of a decision threshold.
The decision threshold of each model was the value that maximized the MCC on validation predictions from its training portion, so test compounds never influenced a threshold.
For the zero-shot LLM, the threshold was set on the training compounds of each fold.
In each fold, the metrics were averaged over the seeds or repeat runs of a model, and we report the mean and standard deviation across the five folds.
Differences between models are described by paired differences per fold.
Further metrics are reported in Table~S8.

To examine the learned representation, we extracted the penultimate layer of the classifier for the training compounds and the panel compounds from one network of the final ensemble.
Principal component analysis was fitted on the training compounds and applied to the panel compounds.
The class densities are Gaussian kernel density estimates on the training compounds.
The readout of the message-passing layers was analyzed in the same way.

\subsection{Calibration}

The output of the distilled model was calibrated with Platt scaling,\cite{platt_probabilistic_1999} a logistic function of the logit of the ensemble-mean output, fitted on the out-of-fold predictions for the training compounds.
To evaluate the calibration on compounds that were not used to fit it, the calibrator was cross-fitted, so that each tenth of the compounds was calibrated by a fit on the other nine tenths.
Calibration is summarized by the expected calibration error (ECE),\cite{guo_calibration_2017} computed over ten bins of equal width, and by the Brier score.
The fitted parameters are given in Section~S5 of the Supporting Information.

Three quantities describe the reliability of each prediction, namely the standard deviation of the outputs of the ten networks, the Tanimoto similarity between the compound and the most similar training compound, and the distance of the ensemble-mean output from 0.5.
A prediction passes the reliability checks when the standard deviation is at most 0.15, the similarity is at least 0.5, and the distance is at least 0.3.
These cut-offs were set on an earlier model and applied unchanged.

\subsection{External Benchmarking}

The external panel comprises the 50 APIs of Groth et al.,\cite{groth_predicting_2026} with structures resolved from names and CAS numbers and labels from their OECD 301D data.
All panel compounds were removed from the training data of the distilled model, as described under Data.
The panel compounds were classified by the final model at the decision threshold determined on its training compounds, and by the zero-shot LLM at a threshold set on the same compounds.
The results of BIOWIN,\cite{tunkel_predicting_2000} VEGA,\cite{pizzo_silico_2013} OCHEM,\cite{vorberg_modeling_2014} OPERA,\cite{mansouri_opera_2018} TOXTREE,\cite{patlewicz_evaluation_2008} and the model of Lunghini et al.\cite{lunghini_modelling_2020} were taken from Groth et al., including the coverage of each tool, which is the fraction of the 50 APIs that it predicted within its applicability domain.
We report coverage, accuracy, sensitivity, specificity, and balanced accuracy.
Confidence intervals of proportions are Wilson 95\% intervals.
The error bars of our models show the spread of each metric when the standard deviation of the ensemble is propagated by Monte Carlo sampling.

\subsection{OECD (Q)SAR Assessment Framework}

For each prediction, the OECD (Q)SAR Assessment Framework asks whether the input is correct (P1), whether the substance lies within the applicability domain (P2), whether the prediction is reliable (P3), and whether the outcome is fit for the regulatory purpose (P4).\cite{oecd_qsar_2023}
We addressed these elements with the canonicalization of the input structure (P1), the similarity to the most similar training compound (P2), the standard deviation of the ensemble (P3), and the distance of the output from 0.5 (P4).
These checks provide evidence for each element.
The framework does not define them as criteria, and they do not constitute a regulatory assessment.
The ratings of the other tools are our reading of what each tool reports.

\subsection{Screening Protocol}

The final model scored three compound libraries, namely the small molecules of ChEMBL~36,\cite{zdrazil_chembl_2024} the COCONUT collection of natural products,\cite{chandrasekhar_coconut_2025} and a random sample of 200,000 molecules from the Enamine REAL database.\cite{grygorenko_generating_2020}
Entries that Chemperium cannot process, because they have more than 120 bonds or contain unsupported elements, were left out.
For every molecule, we recorded the calibrated P(RB), the three reliability quantities, and the degradation predicted by a second model.
This model has the same frozen layers as the classifier and was trained on the measured degradation with a linear output.
From the two outputs, each molecule was assigned to one of the five steps of the biodegradability scale (Figure~\ref{fig:overview}C).
For visualization, the penultimate-layer representations of the unique structures were arranged with TMAP\cite{probst_visualization_2020,flores_sepulveda_proteins_2026} and colored by the step on the scale.
The library versions, the cut-offs of the scale, and the TMAP settings are given in Section~S7 of the Supporting Information.

\subsection{Software, Data, and Code Availability}

The graph, multimodal, and distilled models described under Model Architecture were implemented in Chemperium\cite{dobbelaere_geometric_2024} with PyTorch,\cite{paszke_pytorch_2019} RDKit,\cite{landrum_rdkit_2024} scikit-learn,\cite{pedregosa_scikit-learn_2011} Optuna,\cite{akiba_optuna_2019} and Sentence-Transformers.\cite{reimers_sentence-bert_2019}
CheMeleon\cite{burns_deep_2026} was fine-tuned with Chemprop,\cite{heid_chemprop_2024} and the atlas layout was computed with TMAP.\cite{probst_visualization_2020,flores_sepulveda_proteins_2026}
The models were trained on NVIDIA V100, A100, and H100 GPUs of the Flemish Supercomputer Center.
The code is available at \url{https://github.com/mrodobbe/chemperium-biodeg}.
The software versions are listed in Section~S8 of the Supporting Information.

\FloatBarrier
\section{Results and Discussion}

\FloatBarrier

\subsection{Chemical Descriptions Improve Prediction across Random and Scaffold Splits}

\begin{figure}[htbp]
  \centering
  \includegraphics[width=\linewidth]{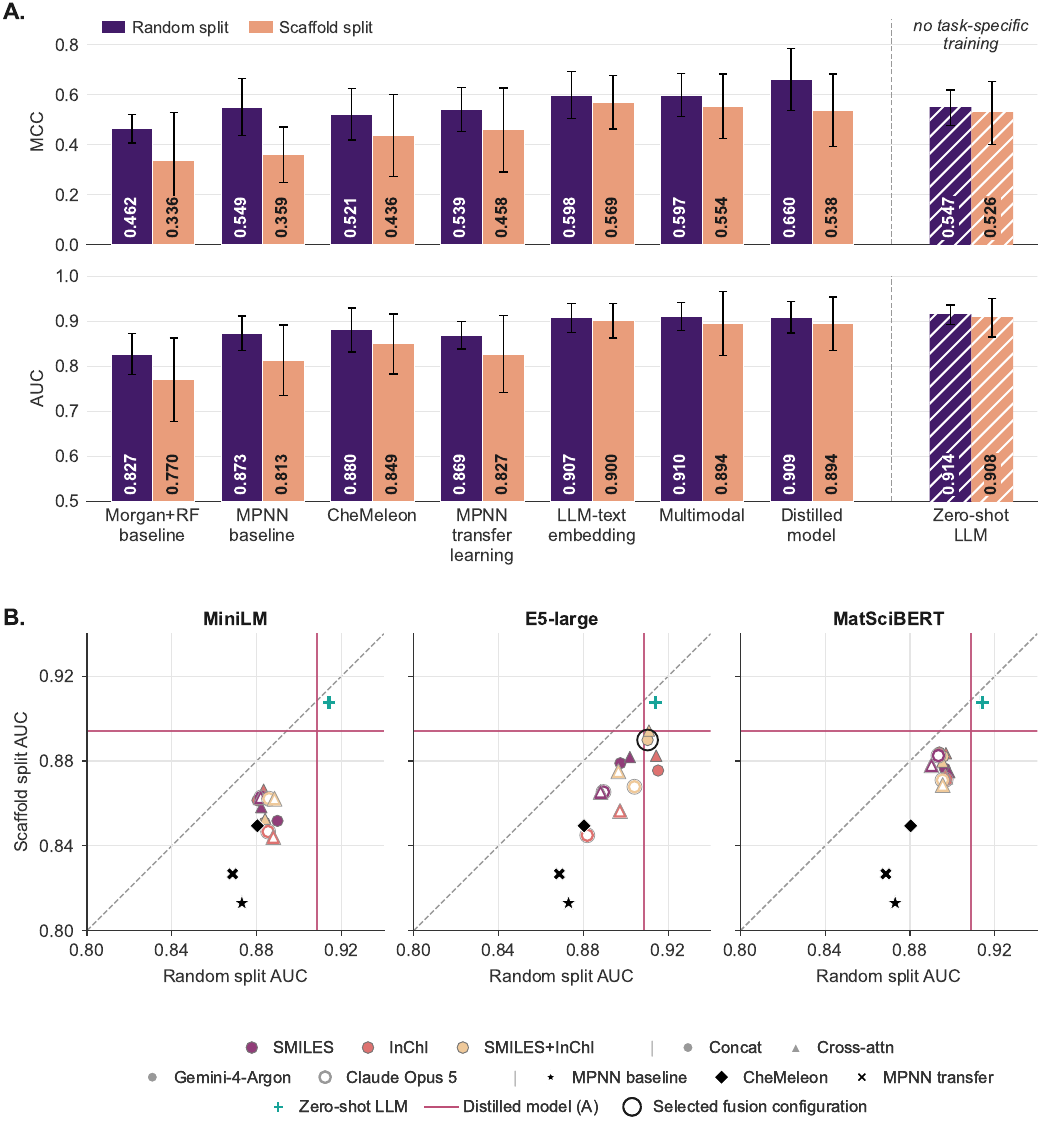}
  \caption{Model performance under random and scaffold splits. (A) Matthews correlation coefficient (MCC) and area under the receiver operating characteristic curve (AUC) from fivefold cross-validation. Bars show the mean and error bars the standard deviation across the five folds, with seeds or repeat runs averaged within each fold. Decision thresholds were set on training data only. The zero-shot LLM received no task-specific training. (B) Random- versus scaffold-split AUC of the multimodal models for each text encoder. Filled markers use Gemini~4 Argon descriptions and open markers use Claude Opus~5 descriptions. Colors indicate the molecular identifier given to the language model. Pink lines mark the distilled model, and the black circle marks the multimodal model shown in A. Points on the dashed diagonal perform equally under both splits.}
  \label{fig:benchmark}
\end{figure}

Models trained on molecular structure alone reached MCCs of at most 0.55 and lost performance on compounds with unseen scaffolds (Figure~\ref{fig:benchmark}A). In fivefold cross-validation on the 623 closed-bottle compounds with random splits, the random forest on molecular fingerprints (Morgan+RF) reached an MCC of $0.462 \pm 0.057$, and the three graph neural networks performed similarly to one another (D-MPNN $0.549 \pm 0.114$, CheMeleon $0.521 \pm 0.103$, transfer-learned MPNN $0.539 \pm 0.088$). Under scaffold splits, in which the test compounds share no Bemis--Murcko scaffold with the training compounds, the MCC of Morgan+RF and the D-MPNN dropped to 0.336 and 0.359. This is consistent with earlier reports that graph neural networks do not outperform classical models on this endpoint.\cite{lee_comparative_2022} The two pretrained networks retained more of their performance (CheMeleon 0.436, transfer-learned MPNN 0.458). The transfer-learned MPNN exceeded the D-MPNN in four of five scaffold folds, by 0.100 on average, indicating that pretraining on a related biodegradability dataset helps a model generalize to new scaffolds.

Language models captured more of the biodegradability signal than the structure-based models, even without training on the dataset (Figure~\ref{fig:benchmark}A). When Gemini~4 Argon was prompted to give the probability that each compound is readily biodegradable from its SMILES string (zero-shot LLM), it reached an AUC of $0.914 \pm 0.022$ under random splits and $0.908 \pm 0.043$ under scaffold splits, above all structure-based models (0.827--0.880 and 0.770--0.849). Its MCC (0.547 and 0.526) was comparable to that of the graph neural networks under random splits and higher under scaffold splits. The zero-shot LLM thus ranks compounds by biodegradability better than the graph neural networks, but when its predicted value is turned into a binary RB or NRB label, it classifies the compounds of a random split about equally well. Because the zero-shot LLM is not trained on the dataset, its performance hardly differed between the two splitting schemes. Four repeated runs gave random-split AUCs between 0.909 and 0.926. We then used the same LLM in a different way. Instead of a prediction, we asked for a short description of the structural features of each compound that are relevant to biodegradation. A text encoder converted each description into a numerical vector, and a feed-forward network was trained on these vectors to predict the RB or NRB label (LLM-text embedding). This model reached a higher MCC than the zero-shot LLM ($0.598 \pm 0.095$ and $0.569 \pm 0.108$) at a similar AUC (0.907 and 0.900). It also exceeded the transfer-learned MPNN in four of five folds under each split, by 0.058 and 0.110 on average, although its only input is the text description.

Adding the molecular graph to the description did not improve on the description alone (Figure~\ref{fig:benchmark}A). The multimodal model combines the representation of the transfer-learned MPNN and the vector of the description in one network. It reached an MCC of $0.597 \pm 0.086$ under random splits and $0.554 \pm 0.129$ under scaffold splits. This is practically the same as the LLM-text embedding model (differences of 0.000 and $-0.015$) and higher than the transfer-learned MPNN in four of five folds under each split (0.058 and 0.095 on average). In this configuration, the graph representation therefore adds little to what the description already provides. The comparison held across 36 combinations of two LLMs, three input formats, three text encoders, and two fusion methods (Figure~\ref{fig:benchmark}B). All 36 exceeded the transfer-learned MPNN in AUC under both splits (0.880--0.915 against 0.869 under random splits, and 0.844--0.894 against 0.827 under scaffold splits). The choice of LLM, input format, and fusion method changed the mean AUC by 0.01 or less. Descriptions written from the SMILES string, from the InChI, and from both gave mean AUCs of 0.891, 0.894, and 0.895 under random splits and 0.870, 0.866, and 0.871 under scaffold splits, so giving the LLM two identifiers of the same structure brought no gain. Only the text encoder had a larger effect, of up to 0.02. Models with MiniLM scored lower (mean AUC 0.885 and 0.857) than those with E5-large (0.901 and 0.873) or MatSciBERT (0.895 and 0.877). MiniLM reads at most 256 tokens and truncated most of the Claude Opus~5 descriptions and some of the Gemini~4 Argon descriptions, which may explain part of this difference.

The information in the descriptions can be transferred into a model that needs only the molecular graph (Figure~\ref{fig:benchmark}A). Calling an LLM for every prediction is impractical when millions of molecules are screened. We therefore trained a graph neural network to predict the description vectors of 115,000 ChEMBL molecules from their molecular graphs, and then fine-tuned it on the closed-bottle labels with its message-passing layers frozen. This distilled model reached an MCC of $0.660 \pm 0.125$ under random splits and $0.538 \pm 0.145$ under scaffold splits, with AUCs of $0.909 \pm 0.035$ and $0.894 \pm 0.059$. Its AUC matched that of the LLM-text embedding and multimodal models (differences of at most 0.006) and that of the zero-shot LLM (0.914 and 0.908), although it never receives a description of the compounds it predicts. Its MCC was higher than that of the two description-based models under random splits (by 0.062) and similar under scaffold splits ($-0.031$ and $-0.016$), but these differences are within the standard deviation across folds (0.09--0.15). Compared with the D-MPNN, which uses the same input, the distilled model gained 0.110 in MCC under random splits and 0.179 under scaffold splits, and its AUC was higher in all ten folds. Under scaffold splits, it identified 51\% of the RB compounds on average, against 37\% for the D-MPNN, at specificities of 95\% and 93\% (Table~S8). This gain comes from the distillation step and not from the architecture. The same network trained on the closed-bottle labels without distillation reached AUCs of 0.875 and 0.827, lower than the distilled model in all ten folds.

\FloatBarrier
\subsection{Descriptions Help the Model Recognize Readily Biodegradable Compounds}

\begin{figure}[htbp]
  \centering
  \includegraphics[width=\linewidth]{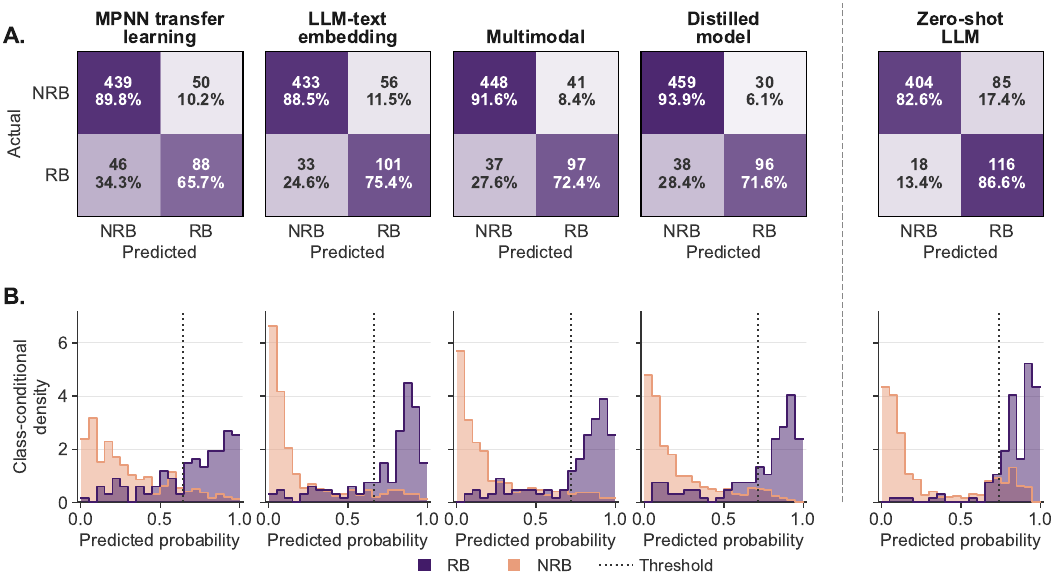}
  \caption{Classification errors and class separation under random splits. (A) Confusion matrices pooled over the test folds of fivefold cross-validation (623 compounds). The outputs of the three seeds of a trained model, or of the four runs of the zero-shot LLM, are averaged before classification. Each model is evaluated at the decision threshold that maximizes MCC on validation predictions from its training data. Percentages refer to the actual class. (B) Distributions of the averaged output for readily biodegradable (RB) and not readily biodegradable (NRB) compounds. The probabilities of the trained models are shown before calibration. The dotted line marks the mean decision threshold over the five folds (0.65 for the transfer-learned MPNN, 0.66 for the LLM-text embedding model, 0.72 for the multimodal and the distilled model, and 0.74 for the zero-shot LLM).}
  \label{fig:calibration}
\end{figure}

Models that use LLM descriptions identified more readily biodegradable compounds than the transfer-learned MPNN (Figure~\ref{fig:calibration}A). Pooled over the test folds of the random splits, the transfer-learned MPNN identified 88 of the 134 RB compounds (sensitivity 65.7\%) and labeled 50 of the 489 NRB compounds as RB. The LLM-text embedding and multimodal models identified 101 and 97 RB compounds (sensitivity 75.4\% and 72.4\%), with 56 and 41 false positives. The distilled model identified 96 RB compounds (sensitivity 71.6\%) and had the fewest false positives of all models (30, specificity 93.9\%). The zero-shot LLM found the most RB compounds (116, sensitivity 86.6\%) but also produced the most false positives (85, specificity 82.6\%), which explains why its high AUC does not lead to a higher MCC. The distilled model had the highest precision, with 76.2\% of its RB predictions correct against 57.7\% to 70.3\% for the other models. The negative predictive value differed less, with 90.5\% to 95.7\% of the NRB predictions correct across the models. This balance matters because existing tools were found to predict either RB or NRB pharmaceuticals accurately, but not both.\cite{groth_predicting_2026} Which balance is preferable depends on the decision. A false positive costs an unnecessary test and can direct synthesis effort toward a persistent candidate, whereas a false negative removes a degradable candidate from further consideration.

The models that use LLM descriptions also separated the two classes more clearly than the transfer-learned MPNN (Figure~\ref{fig:calibration}B). The transfer-learned MPNN assigned a probability between 0.3 and 0.7 to 29\% of the compounds, compared with 15\% for the LLM-text embedding model, 18\% for the multimodal model, and 19\% for the distilled model. These three models placed 64--70\% of the NRB compounds below 0.2 and 70--75\% of the RB compounds above 0.7, against 47\% and 60\% for the transfer-learned MPNN. The zero-shot LLM separated the classes in a similar way, but a second group of NRB compounds (103 of 489) received a predicted probability above 0.7, which accounts for most of its false positives. In the closed-bottle test, these compounds reached a median degradation of 20\%, whereas the median of all NRB compounds was 4\%. Three in ten of them degraded between 40\% and 60\%, which is just below the pass level. This indicates that part of the false positives of the zero-shot LLM are partly degradable compounds that the binary label assigns to the NRB class. The distilled model maintained this separation without receiving a description, which indicates that distillation preserves the part of the description that distinguishes RB from NRB compounds.

\begin{figure}[htbp]
  \centering
  \includegraphics[width=3.1in]{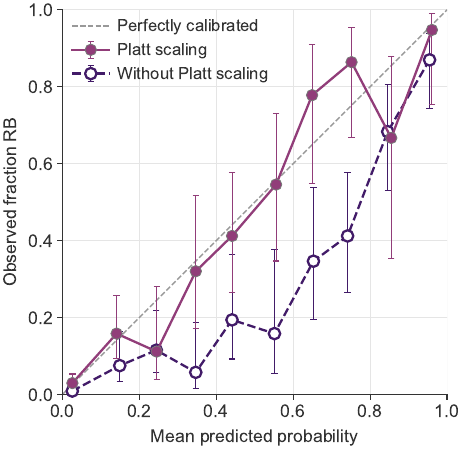}
  \caption{Reliability of the distilled model before and after Platt scaling. Out-of-fold predictions for the 595 training compounds are grouped into ten bins of equal width. Each point shows the observed fraction of readily biodegradable (RB) compounds against the mean predicted probability in a bin. Error bars are Wilson 95\% confidence intervals. The Platt calibrator was cross-fitted, so each compound was calibrated by a model fitted without it.}
  \label{fig:reliability}
\end{figure}

The raw output of the distilled model overestimated the probability of ready biodegradability (Figure~\ref{fig:reliability}). The final model was trained on 595 compounds, which are the 623 compounds without the 28 that also belong to the external panel. Of these 595 training compounds, 19.5\% are RB, whereas the mean out-of-fold prediction was 0.32. Only 16\% of the compounds with a raw output between 0.5 and 0.6 were RB. This overestimation is the expected effect of the class weight used during training, which makes the model more sensitive to the minority class. Because the shift leaves the ranking of compounds unchanged, we rescaled the raw output with Platt scaling to obtain a probability. After scaling, the observed fraction of RB compounds followed the predicted probability across all ten bins, and the expected calibration error decreased from 0.121 to 0.025 (Brier score from 0.112 to 0.086). The calibrated value can therefore be read as a frequency, since 55\% of the compounds with a calibrated probability between 0.5 and 0.6 were RB.

\FloatBarrier
\subsection{The Learned Representation Orders Compounds by Biodegradability}

\begin{figure}[htbp]
  \centering
  \includegraphics[width=\linewidth]{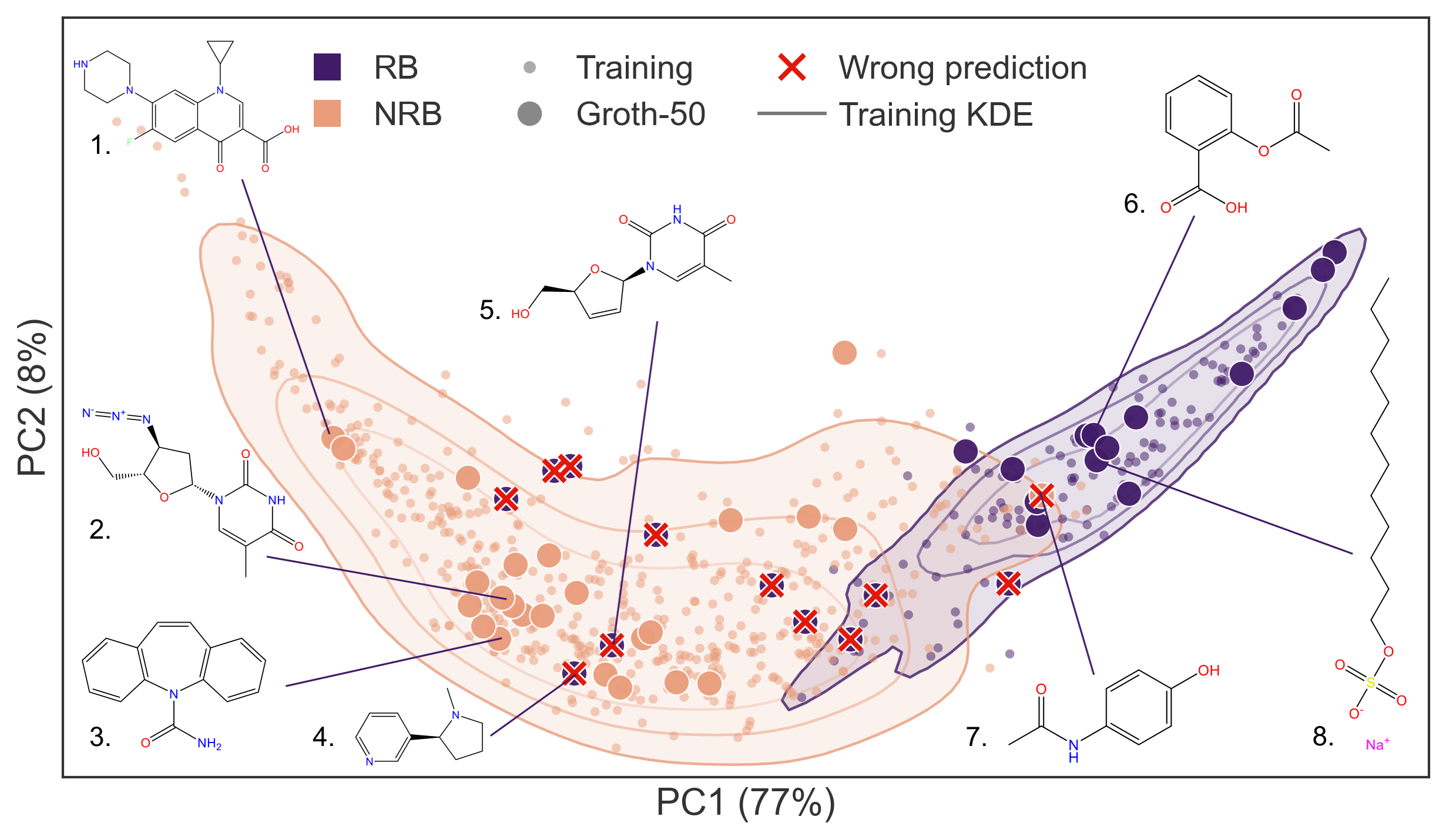}
  \caption{Principal component analysis of the training set and the Groth-50 panel in the distilled model. The penultimate layer of the classifier is projected onto its two directions of largest variance. The projection was fitted on the 595 training compounds (small points) and applied to the 50 panel compounds (large points). Colors show the experimental label, and contours show the density of the training compounds in each class. Red crosses mark the 12 panel compounds that the model misclassified. Structures are shown for ciprofloxacin~\textbf{1}, zidovudine~\textbf{2}, carbamazepine~\textbf{3}, nicotine~\textbf{4}, stavudine~\textbf{5}, aspirin~\textbf{6}, paracetamol~\textbf{7}, and sodium lauryl sulfate~\textbf{8}. One training compound lies outside the plotted range.}
  \label{fig:latent}
\end{figure}

To visualize what the distilled model has learned, we investigate its hidden layers.
These layers are successive internal representations of the chemical information, projected here into two dimensions by principal-component analysis.
Those closest to the classification output are most shaped by the task.
In the readout of the message-passing layers, which were trained only to reproduce the description vectors, readily and not readily biodegradable compounds overlap substantially (Figure~S1).
In the penultimate layer (Figure~\ref{fig:latent}), directly before the classifier, the compounds order along a curved band from RB to NRB with largely separate class densities, and the first principal component explains 77\% of the variance.
This progressive separation shows where in the network the two classes diverge, though not which molecular features drive the divergence.
For the same architecture trained without distillation, the first component explains 92\% of the variance, so the near-one-dimensional ordering is largely a consequence of the binary training objective.
The distilled model retains more variance off this axis, which indicates that the frozen message-passing layers preserve structural information beyond the classification task.
The LLM descriptions from which the model was distilled refer to the same properties (Table~S3).
They mention halogens and ester groups for every compound that contains them, and describe halogens as hindering degradation in 82\% of these compounds and esters as promoting it in 95\%.
These are established rules of thumb,\cite{boethling_designing_2007} which the LLMs most likely learned from the scientific text they were trained on.

We mapped the 50 panel compounds from Groth et~al.\cite{groth_predicting_2026} onto the penultimate-layer representation.
Short-chain carboxylic acids, aspirin, and sodium lauryl sulfate follow the same order in the RB region, while heterocyclic drugs such as carbamazepine and ciprofloxacin are placed far into the NRB region.
Eleven of the twelve misclassified panel compounds are RB compounds that lie in the NRB region.
Three of them are fluorinated anilines or phenols, for which halogenation is generally expected to hinder biodegradation.\cite{boethling_designing_2007}
Paracetamol is the only NRB compound that falls among the RB compounds.
It is not readily biodegradable in the closed-bottle test but is reported as readily biodegradable in the MITI-I test (OECD 301C).\cite{yin_prediction_2023}
These results are not in conflict, because the two tests differ.
The closed-bottle test has a lower density and diversity of bacteria, so degraders are less likely to be present, which makes it the more stringent test.\cite{oecd_test_1992}
The error of the model thus concerns a compound that degrades when more degraders are present.
Conversely, the RB nucleoside stavudine lies in the NRB region close to its NRB analogue zidovudine, which carries a 3$'$-azido group.
Distinguishing such close analogues with opposite labels is exactly the challenge of early screening,\cite{coll_early_2023} and for compounds whose result depends on the test the continuous probability score adds resolution that the binary label discards.

\FloatBarrier
\subsection{Applicability and Uncertainty Checks Trade Coverage for Reliability}

\begin{figure}[htbp]
  \centering
  \includegraphics[width=\linewidth]{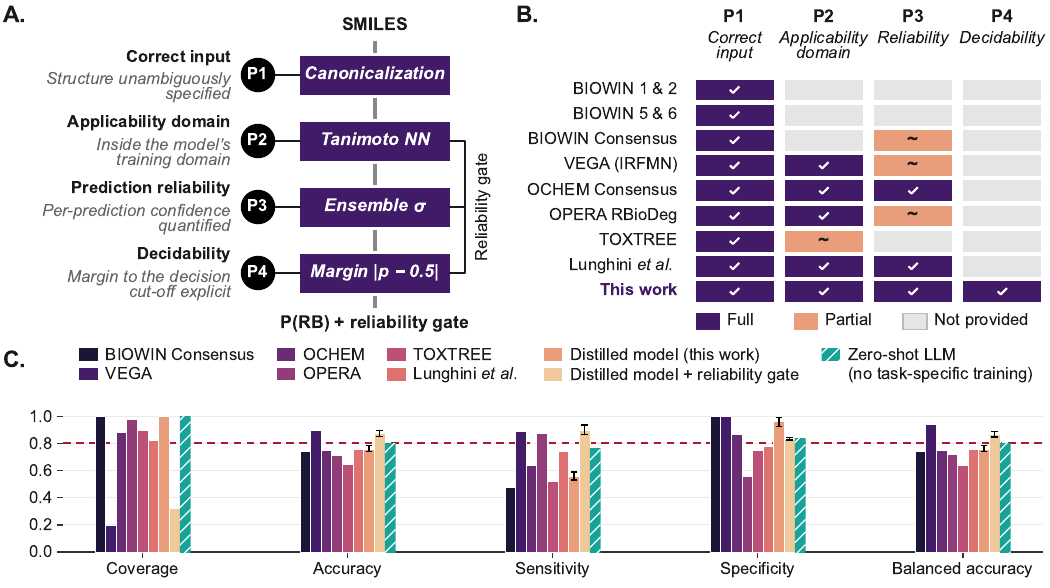}
  \caption{Prediction checklist and comparison with other tools. (A) Checks that the model reports for the four elements of the OECD prediction checklist. The checks for P2 to P4 form the reliability gate. (B) Evidence reported by open biodegradability tools for the same elements. The ratings are our interpretation (see Supporting Information). (C) Comparison of the distilled model with published tools and the zero-shot LLM on the Groth-50 panel. The reliability gate retains 16 of the 50 compounds. Results for the published tools are taken from Groth et~al.\cite{groth_predicting_2026} Error bars reflect the spread between ensemble members, estimated from 20,000 simulations. The dashed line marks an accuracy of 80\%, which is commonly required of such tools.}
  \label{fig:oecd}
\end{figure}

With every prediction, our distilled model reports evidence relevant to the four elements that the OECD (Q)SAR Assessment Framework requires of an individual prediction (Figure~\ref{fig:oecd}A). The framework asks that the input structure is correct, that the compound lies within the applicability domain, that the prediction is reliable, and that it is fit for its purpose. Our model provides the canonicalized structure, the similarity of the compound to the training compounds, the agreement between the ten ensemble members, and the distance of the predicted probability from 0.5. The last quantity is a proxy for fitness for purpose, not a direct assessment of it. Existing open tools provide less of this evidence (Figure~\ref{fig:oecd}B). All of them verify the input structure, and five of eight define an applicability domain at least partially. Two quantify the reliability of individual predictions and three do so partially, and none reports how far a prediction lies from its decision threshold. The ratings of the other tools are our interpretation of what each tool reports, and their basis is given in the Supporting Information.

Each of the three quantitative checks separated more reliable from less reliable predictions in cross-validation (Table~S9). These predictions are for the test compounds of each fold, which the model did not see during training. Predictions with a probability below 0.2 or above 0.8 were correct in 94\% of cases, whereas those between 0.2 and 0.8 were correct in 77\%. Predictions on which the ten ensemble members agreed closely were correct in 91\% of cases, against 75\% when they disagreed. Predictions for compounds that resemble a training compound were correct in 91\% of cases, against 85\% for the other compounds. The accuracy increased with the number of checks passed, from 66\% for predictions that passed none to 95\% for the 32\% of predictions that passed all three.

On the external panel of 50 APIs, the distilled model classified 38 compounds correctly, an accuracy of 76\% with a 95\% confidence interval from 63\% to 86\% (Figure~\ref{fig:oecd}C). These compounds had been removed from all training data. The model is cautious in assigning the RB label. It labeled 15 of the 50 APIs as RB, and 14 of these were RB in the test, but it missed 11 of the 25 RB compounds. For a chemist, this means that a predicted RB label can be trusted, whereas a predicted NRB label does not exclude that the compound degrades. The published tools make the same trade in different proportions. BIOWIN Consensus, the only one that covers all 50 compounds, made no false RB prediction but found only 12 of the 25 RB compounds, whereas OPERA found most RB compounds and labeled almost half of the NRB compounds as RB. The zero-shot LLM lies between these two and classified 40 compounds correctly, with 19 RB compounds found and four false RB predictions. The panel was published in March 2026, at the knowledge cutoff of Gemini~4 Argon, so the LLM is unlikely to have seen the compiled table. Individual test results for these APIs may appear in older regulatory databases, however, so its panel accuracy may partly reflect memorized labels rather than chemical reasoning. Groth et~al.\cite{groth_predicting_2026} consider an accuracy of 80\% the minimum for reliable in silico predictions. The zero-shot LLM reached 80\% in two of its four runs and 76\% and 78\% in the other two. The distilled model, at 76\%, and the published tools that cover most of the panel, at 64\% to 76\%, did not reach it on the full panel.

For the compounds that pass all three reliability checks, the point estimate of the accuracy reaches 88\% (Figure~\ref{fig:oecd}C). Of the 50 APIs, 16 passed the checks and 14 of these were classified correctly, an accuracy of 88\% with a 95\% confidence interval from 64\% to 97\%, so the sample is too small to confirm that the gated accuracy exceeds 80\%. The two errors were (S)-nicotine, an RB compound predicted NRB, and paracetamol, an NRB compound predicted RB, for which the MITI-I test reports the opposite result, as discussed above. Of the 34 APIs that failed, 28 have no similar compound in the training data. VEGA shows the same trade between coverage and accuracy and reaches 90\% on the 10 APIs inside its applicability domain. A compound that fails the checks should be tested before it is dropped from consideration.

\FloatBarrier
\subsection{Screening Maps Predicted Biodegradability across Chemical Space}

\begin{figure}[htbp]
  \centering
  \includegraphics[width=\linewidth]{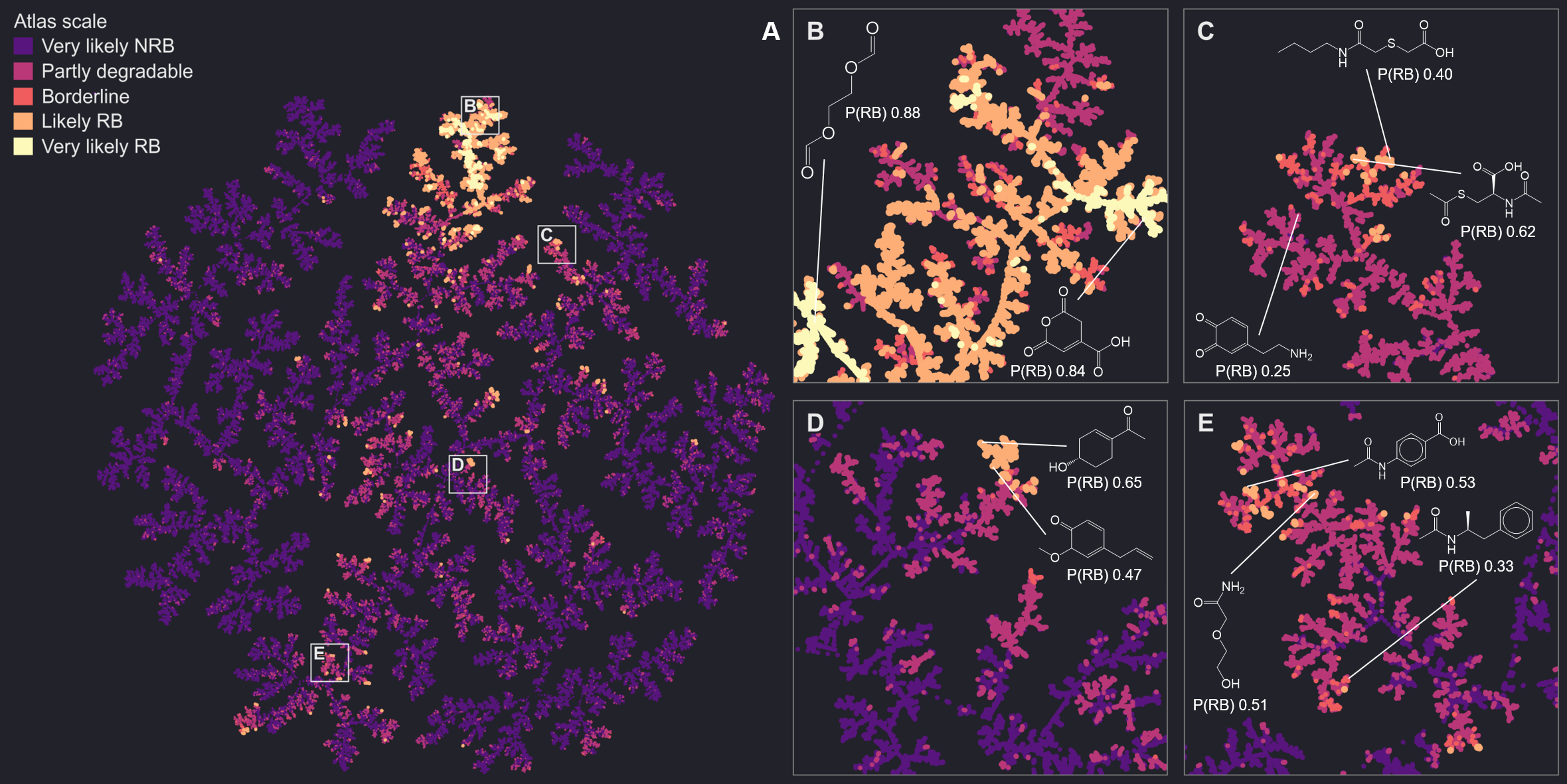}
  \caption{Biodegradability atlas and examples. (A) TMAP visualization of the 2.6 million screened molecules from COCONUT, ChEMBL, and Enamine REAL. The tree map (TMAP) algorithm builds a nearest-neighbor graph of the learned representations and embeds it in two dimensions, so similar molecules lie on the same branch. We color the points by their class on the biodegradability scale. For clarity, we draw 500,000 molecules, including all that are classified as likely or very likely RB. (B--E) Examples of molecules from the four regions marked in A, shown at the same magnification with their calibrated P(RB).}
  \label{fig:atlas}
\end{figure}

Predicted ready biodegradability is rare across drug-like chemical space (Figure~\ref{fig:atlas}). We screened 2.66 million entries from three libraries with the distilled model, and 1.8\% of them were predicted RB. The share was 5.5\% for the natural products in COCONUT, 0.83\% for the compounds in ChEMBL, and 0.01\% for the Enamine REAL sample, in which 20 of 200,000 molecules were predicted RB. Natural products therefore account for 67\% of the predicted RB entries, although they make up 22\% of the screen. A possible explanation is that microorganisms have been exposed to natural-product scaffolds for far longer than to synthetic ones. Of the 3,119 approved drugs in ChEMBL, 114 were predicted RB. This share of 3.7\% is expected, because drug candidates are optimized for metabolic stability.\cite{kummerer_pharmaceuticals_2010} However, only 9\% of the approved drugs have a similar compound in the training data, so most of these predictions are extrapolations.

An NRB label does not tell a chemist how far a compound degrades. A compound that reaches 50\% in the closed-bottle test and one that reaches 5\% are both NRB, and the classifier is trained to give both a low probability. We therefore trained a second model on the measured percentage of degradation itself. For compounds that it had not seen during training, its predictions were off by 14 percentage points on average, against 27 points when every compound is simply assigned the average of the training compounds. We combined the two models into a biodegradability scale with five steps (Figure~\ref{fig:overview}C). Compounds that are predicted RB are called very likely RB or likely RB, depending on their probability. The boundary between likely RB and borderline is the decision threshold that maximizes the MCC (calibrated P(RB) = 0.355), not a 50\% probability. The other compounds are called borderline, partly degradable, or very likely NRB, depending on their predicted percentage of degradation. Bading et~al.\cite{bading_assessments_2025} classify measured degradation in a similar way, as readily, moderately, slightly, or non-biodegradable. The steps agree with what the test measured. Of the compounds placed in the highest step, 95\% were RB and their measured degradation was 76\% on average, whereas in the lowest step 3\% were RB and the average was 6\% (Figure~S2). In the screen, 84\% of the molecules fall into the lowest step and 13\% are predicted to be partly degradable.

Most of the screened molecules lie outside the training domain of the model. Only 1.3\% of the entries have a training compound with a similarity of 0.5 or higher, and 0.73\% pass all three reliability checks. The similarity check decides this outcome, because more than 90\% of the entries pass each of the other two checks. The Enamine REAL sample lies almost entirely outside the domain, with 18 of 200,000 molecules that have a similar training compound. Because the Platt calibrator was fitted on the training data, where 19.5\% of the compounds are RB, it overestimates the probability of ready biodegradability in the screened libraries, where RB compounds are rarer. The ranking of compounds is not affected. Among the entries predicted RB, 3,347 pass all three checks, of which 2,129 come from COCONUT and 1,218 from ChEMBL. These are the predictions that are both positive and supported by the training data, which makes them the first candidates for experimental testing.

To see where the molecules predicted RB lie in chemical space, we visualized all screened molecules as a biodegradability atlas (Figure~\ref{fig:atlas}A). The atlas was built with tree map (TMAP),\cite{probst_visualization_2020,flores_sepulveda_proteins_2026} a method that displays a high-dimensional space as a tree-like graph, from the internal representation that the distilled model computes for each molecule. Molecules that the model treats as similar therefore share a branch, and the colors correspond to the five steps of the biodegradability scale. The molecules predicted RB lie together in a few branches. For example, a large sub-tree at the top of the atlas consists mainly of aliphatic esters and lactones, and 8,277 of the 15,783 molecules in the enlarged view are predicted RB (Figure~\ref{fig:atlas}B). Elsewhere, the predicted RB molecules form small groups within branches that are otherwise NRB. Three such regions contain amino-acid derivatives, small cyclic ketones and alcohols, and amides and carboxylic acids, and about 1\% of the molecules in each view are predicted RB (Figure~\ref{fig:atlas}C--E). The chemistry of these regions agrees with the rules of thumb of Boethling et~al.,\cite{boethling_designing_2007} who list ester and amide bonds, hydroxyl and carboxyl groups, and unbranched alkyl chains among the features that promote biodegradation. Puhlmann et~al.\cite{puhlmann_towards_2021} discuss further rules for APIs. The atlas shows where less persistent analogues of a drug candidate might be found. Whether an individual compound is readily biodegradable can only be established by testing.

\FloatBarrier
\subsection{Environmental Implications and Limitations}

Predicting biodegradability from molecular structure lets drug developers screen candidates before synthesis, when the molecular design can still be adjusted.
This work shows that descriptions written by an LLM carry chemical information that improves the prediction of ready biodegradability beyond what a graph model learns from the available labels.
This information can be transferred into a model that needs only the molecular structure, so no LLM is called when a compound is predicted.
Medicinal chemists can use the calibrated probability and the five-step scale to rank analogues during lead optimization.
The atlas shows where in drug-like chemical space the model predicts ready biodegradability, as a starting point for finding less persistent analogues of a molecule.
For each prediction, the reliability checks indicate whether it is supported by the training data or whether the compound should be tested.
The approach also applies to chemicals other than pharmaceuticals, for which Benign by Design is equally relevant.
Most of the training compounds are not APIs, and such chemicals often have simpler structures than APIs.

A limitation of this study is that the training data consist of 595 compounds measured with a single test, the closed-bottle test.
All measurements come from one laboratory, which benefits the consistency of the data.
However, the predictions are not transferable to other OECD 301 tests, as the different results for paracetamol in the closed-bottle test and the MITI-I test illustrate.
The endpoint also limits what the model can reward.
CIP-Hemi is a ciprofloxacin derivative designed to lose the tetrahydrofuran ring on its nitrogen after excretion, which leaves a less active fragment.\cite{leder_reducing_2021}
It is not mineralized in the closed-bottle test and is labeled NRB.
When these compounds were held out in cross-validation, the model predicted CIP-Hemi and its fragment to be NRB and $\gamma$-butyrolactone, the oxidized form of the cleaved ring, to be RB, in agreement with the measurements.
A design that relies on such a breakdown is therefore only recognized when the fragments are assessed separately.
The LLM descriptions may reflect test results that the language model has seen during its own training.
Part of their information lies in the judgment that the LLM itself expresses.
A text-only model reached an AUC of 0.903 with the full descriptions and 0.853 with descriptions rewritten without any statement on biodegradability, and the closing sentence alone reached 0.829 (Table~S4).
The distilled model is less exposed to this effect, because it was trained on descriptions of ChEMBL molecules, none of which belongs to the closed-bottle set or the external panel.
The text encoder of the distilled model and the configurations of the text-only and multimodal models were each selected once for all folds, from out-of-fold predictions on the training portions.
Because every compound is a training compound in some fold, this selection is not fully independent of the test compounds.
The LLMs used here are commercial models that can change or be withdrawn, so we release the generated descriptions together with the trained models.
Prospective closed-bottle testing of compounds selected from the atlas, inside and outside the applicability domain, would establish whether the predictions translate into measured biodegradability.

\FloatBarrier
\section*{Acknowledgment}

Maarten Dobbelaere acknowledges financial support from the Research Foundation--Flanders (FWO Vlaanderen) through postdoctoral fellowship grant 1266226N and travel grant V414426N. Philippe Schwaller acknowledges support from the NCCR Catalysis (grant number 225147). This project has received funding from the European Union's Horizon Europe research and innovation program under grant agreement 101057816 (TransPharm). The research leading to these results has received funding from the European Research Council under the European Union's Horizon 2020 - Research and Innovation Framework Programme/ERC grant agreement no. 41X00125. The computational resources (Stevin Supercomputer Infrastructure) and services used in this work were provided by the VSC (Flemish Supercomputer Center), funded by Ghent University, FWO, and the Flemish Government, department WEWIS.

Claude Fable 5.2 was used as a writing aid.

%% file: introduction.tex
Active pharmaceutical ingredients (APIs) have been detected in surface waters worldwide for more than two decades.\cite{kolpin_pharmaceuticals_2002,aus_der_beek_pharmaceuticals_2016} Across 1,052 river sites in 104 countries, at least one API exceeded ecotoxicological or antimicrobial-resistance concern levels at over a quarter of the sites.\cite{wilkinson_pharmaceutical_2022}
Among other effects, API residues can alter fish behavior,\cite{brodin_dilute_2013} collapse fish populations,\cite{kidd_collapse_2007} and select for resistant bacteria.\cite{larsson_antibiotic_2022}
One solution to filter out these residues is additional wastewater treatment, which, in the European Union, must largely be financed by API producers.\cite{european_parliament_directive_2024}
However, advanced treatment removes APIs only in part and can form transformation products of unknown toxicity.\cite{kummerer_reducing_2019}
In addition, the highest concentrations are measured in regions without such wastewater infrastructure.\cite{wilkinson_pharmaceutical_2022}

\begin{figure}[htbp]
  \centering
  \includegraphics[width=\linewidth]{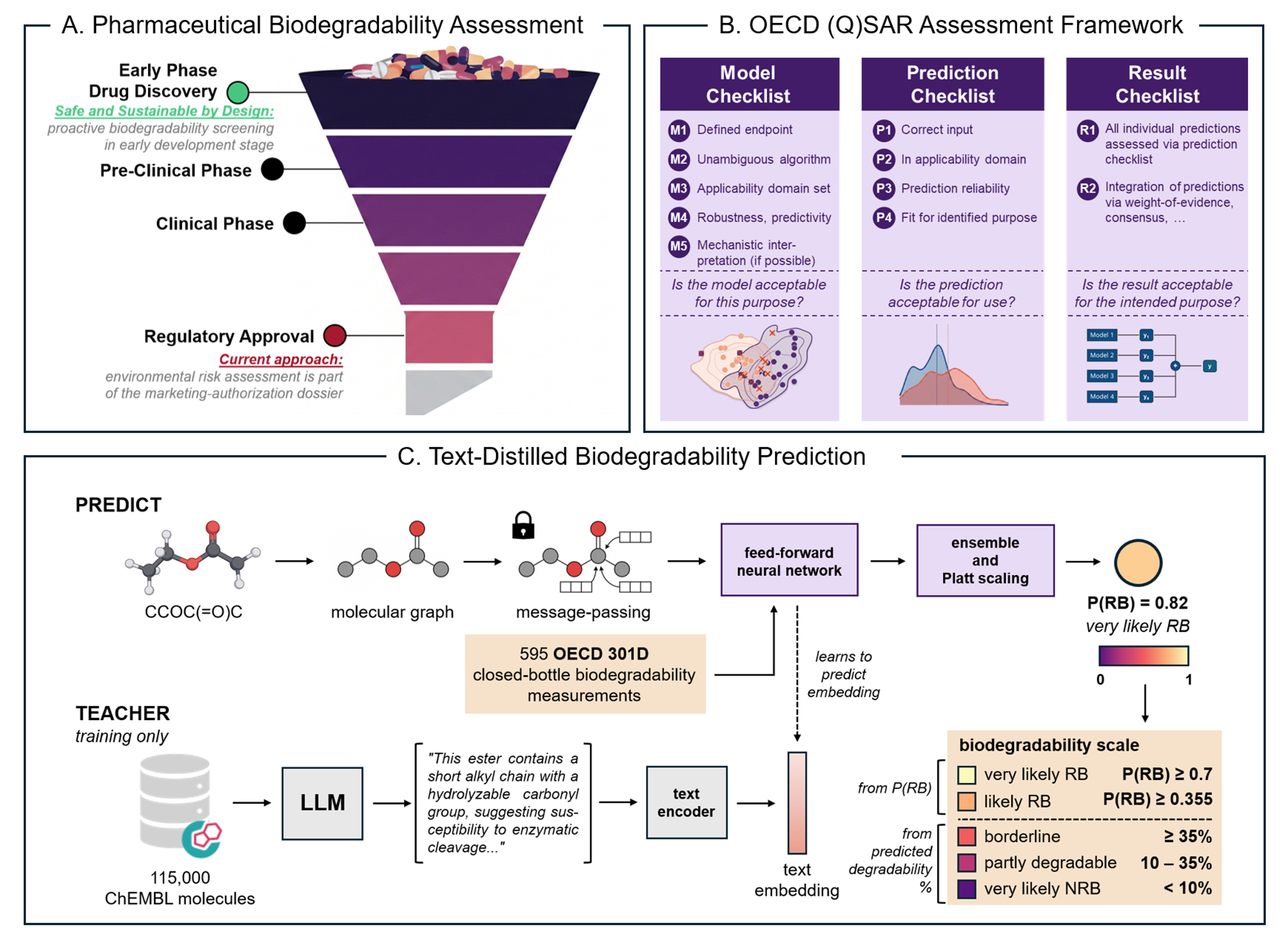}
  \caption{Overview and prediction workflow. (A) Environmental risk assessment is currently part of the marketing-authorization dossier of an API, whereas SSbD calls for proactive environmental biodegradability screening during early development. (B) The OECD (Q)SAR Assessment Framework separates model-, prediction-, and result-level assessment, and its prediction checklist (P1--P4) defines the evidence that the model reports with each prediction. (C) Workflow of the text-distilled model. A language model describes ChEMBL molecules, a text encoder embeds each description, and a graph neural network learns to predict the embedding from the molecular graph. The message-passing layers are then frozen, and the feed-forward network is fitted on closed-bottle test labels. Prediction requires only the molecular graph and returns the calibrated probability of ready biodegradability, P(RB). The biodegradability scale assigns one of five classes from P(RB) and, below 0.355, from the predicted degradation percentage. The example shows ethyl acetate with an illustrative output.}
  \label{fig:overview}
\end{figure}

An alternative to end-of-pipe treatment is Benign by Design, a green chemistry concept aimed at designing new APIs to degrade in the environment at a reasonable rate after use,\cite{kummerer_sustainable_2007,kummerer_drugs_2012} and now part of the European Commission's Safe and Sustainable by Design (SSbD) framework.\cite{european_commission_commission_2022,garmendia_aguirre_safe_2025}
In current-day drug development, environmental risk assessment is only performed during the late development phase, when the API structure is very unlikely to be changed (Figure~\ref{fig:overview}A).\cite{european_medicines_agency_guideline_2024}
Yet, bringing environmental biodegradability to the earliest design stages comes with several challenges.
A drug is optimized for chemical and metabolic stability, which may conflict with biodegradability.\cite{kummerer_pharmaceuticals_2010}
Additionally, medicinal chemists synthesize analogs of the same compound in very small amounts, and testing all of them is unfeasible,\cite{coll_early_2023,puhlmann_designing_2024} since a single biodegradability measurement (e.g., OECD 301D closed-bottle test) takes 28~days without repeats.\cite{oecd_test_1992}
Reliable in silico prediction would allow developers to screen any number of candidate structures before synthesis within a short time and at almost no cost.\cite{coll_early_2023}
Machine learning models are already used in this way to predict toxicity in drug discovery.\cite{seal_machine_2025}

The Organisation for Economic Co-operation and Development (OECD) assesses a biodegradability prediction with reliability checklists for the model, the prediction, and the overall result (Figure~\ref{fig:overview}B).\cite{oecd_qsar_2023}
The model checklist evaluates whether a model is appropriate for the intended use based on criteria regarding the endpoint, algorithm, applicability domain, robustness, and interpretability.
A prediction meets its constraints if the target compound is handled correctly and falls within the applicability domain, and if the prediction is reliable and fit for the identified purpose.
Groth et al.\cite{groth_predicting_2026} benchmarked open-source biodegradability models against this framework on a panel of 50 APIs, and the only model that reached the 80\% accuracy threshold could assess just ten of them.
Most available biodegradability data concern bulk chemicals, whose structures are simpler than those of APIs, which narrows the applicability domain of models trained on them.

Due to data scarcity, most biodegradability predictors are classical quantitative structure--activity relationships,\cite{mansouri_quantitative_2013,vorberg_modeling_2014,lunghini_modelling_2020} while message-passing neural networks are the state of the art in molecular property prediction.\cite{yang_analyzing_2019,heid_chemprop_2024}
These networks learn a property directly from the molecular graph, instead of from descriptors,\cite{gilmer_neural_2017,dobbelaere_geometric_2024} but have not outperformed classical models on this endpoint.\cite{lee_comparative_2022}
Transfer learning overcomes the low-data regime by pre-training on a related endpoint before fine-tuning on a small, high-quality dataset.\cite{vermeire_transfer_2021}
Yet, the proxy datasets available for biodegradability are themselves small.
Foundation models such as CheMeleon,\cite{burns_deep_2026} pretrained on descriptors of about one million molecules, avoid the need for a proxy but learn structure rather than the chemical knowledge that experts apply.

While these models learn molecular structure, large language models (LLMs) trained on scientific text encode chemical knowledge that can support property prediction.\cite{choi_perspective_2025}
Fine-tuned LLMs have matched dedicated models on chemical tasks with limited training data,\cite{jablonka_leveraging_2024} and LLM-planned syntheses were hard to distinguish from human-planned routes by expert chemists.\cite{armstrong_strategy-first_2026}
However, calling an LLM at every prediction is computationally expensive.
Knowledge distillation addresses this cost by training a smaller student model to reproduce the outputs of a larger teacher.\cite{hinton_distilling_2015}
In molecular machine learning, graph encoders have been pre-trained with text representations and deployed without the language model.\cite{lacombe_extracting_2023,zhang_molecular_2024,zhu_moltextnet_2025}
Recent methods predict the missing text embeddings directly from the molecular graph.\cite{xiong_multi--uni_2026}
Text encoders have also been trained to embed SMILES strings and chemical text in a shared space.\cite{segura_bi-semantic_2026}

In this work, we use LLMs as a source of chemical knowledge during training rather than as direct predictors of OECD 301D biodegradability (Figure~\ref{fig:overview}C).
We hypothesize that this knowledge partially compensates for scarce labeled data, while also making an LLM unnecessary at deployment.
We benchmark the resulting text-distilled model against classical, transfer-learned, and multimodal models and against zero-shot LLM predictions on a dataset of 623 molecules,\cite{olsson_experimental_2024} calibrate the predicted probabilities, and examine the learned latent space.
We then evaluate the model against the OECD (Q)SAR Assessment Framework\cite{oecd_qsar_2023} on the 50 APIs from Groth et al.\cite{groth_predicting_2026} and screen 2.6~million compounds from open-source repositories\cite{zdrazil_chembl_2024,chandrasekhar_coconut_2025,grygorenko_generating_2020} for biodegradable drug candidates.

%% file: si.tex
\clearpage
\section*{Supporting Information}
\renewcommand{\thetable}{S\arabic{table}}
\renewcommand{\thefigure}{S\arabic{figure}}
\setcounter{table}{0}
\setcounter{figure}{0}
\AtBeginEnvironment{table}{\small\setlength{\tabcolsep}{4pt}}
\BeforeBeginEnvironment{tabular}{\begin{adjustbox}{max width=\linewidth}}
\AfterEndEnvironment{tabular}{\end{adjustbox}}

\input{si_text_methods}

%% file: si_text_methods.tex
\providecommand{\FloatBarrier}{}

\section*{Section S1. Distillation set}
\addcontentsline{toc}{section}{Section S1. Distillation set}

The distillation set consists of 115,000 molecules drawn at random from a pool of ChEMBL molecules.
The pool was assembled from 35,911 small molecules (molecular weight below 200 and at most 15 heavy atoms) and 114,089 larger, drug-like molecules that were drawn at random from the ChEMBL download used for the screen, 150,000 molecules in total.
For two of the drug-like molecules, the LLM returned no description, so that the pool holds 149,998 molecules.
All molecules are single-fragment structures that contain carbon and have 5 to 100 heavy atoms and a molecular weight between 50 and 1,000.
When the pool was built, every molecule that shares the connectivity block of its InChIKey with a closed-bottle compound, with a compound of the external panel, or with one of their tautomers was removed.
The connectivity block is the same for the stereoisomers, charge states, and salt forms of a compound.
The final set was checked again by canonical SMILES without stereochemistry and by canonical tautomer, and no closed-bottle or panel compound was found.
The drug-like molecules of the pool are also part of the screened ChEMBL library.

\setcounter{table}{0}
\input{si_table_datasets}  %

\FloatBarrier
\section*{Section S2. Text-distilled model}
\addcontentsline{toc}{section}{Section S2. Text-distilled model}

\paragraph{Teacher encoder.}
The descriptions were embedded with Qwen3-Embedding-4B\cite{zhang_qwen3_2025} (checkpoint \texttt{Qwen/Qwen3-Embedding-4B}, revision \texttt{5cf2132a}) through the Sentence-Transformers library, with last-token pooling and L2 normalization, which gives a vector of 2,560 dimensions.
No instruction prefix was used and no token limit was set, so no description was truncated.
Three text encoders were tested as teachers (MiniLM, E5-large, and Qwen3-Embedding-4B) with otherwise identical settings (Table~S2).

\paragraph{Distillation.}
The network is a D-MPNN followed by two feed-forward layers and an output layer with the width of the teacher embedding.
The input is the two-dimensional molecular graph with explicit hydrogen atoms.
The loss is the mean squared error plus 0.1 times the cosine distance between the predicted and the target embedding.
The settings in the table below were selected in a hyperparameter search with Optuna over 50 trials, with fivefold cross-validation and the cosine similarity on the validation molecules as objective.
Ten networks were trained on the 115,000 ChEMBL molecules, each with a different tenth of the molecules held out for early stopping.
On these held-out molecules, the cosine similarity between the predicted and the target embeddings was 0.909 for every network.

\begin{center}
\begin{tabular}{ll}
  \hline
  Setting & Value \\
  \hline
  Message-passing steps & 8 \\
  Message dimension & 512 \\
  Readout & mean pooling, 512 dimensions \\
  Feed-forward layers & 2 $\times$ 1,024 units \\
  Output layer & 2,560 units \\
  Dropout & 0.2 \\
  Optimizer & Adam \\
  Initial learning rate & $5.57 \times 10^{-4}$ \\
  Learning-rate decay per epoch & 0.96 \\
  Batch size & 128 \\
  Maximum number of epochs & 300 \\
  Early stopping & 50 epochs without improvement \\
  \hline
\end{tabular}
\end{center}

\paragraph{Fine-tuning.}
The output layer of each network is replaced by a single sigmoid unit.
The message-passing layers and the readout are frozen, and the two feed-forward layers, which start from their distilled weights, are trained together with the new output unit on the closed-bottle labels.
The loss is the binary cross-entropy with the RB class weighted by the ratio of NRB to RB compounds in the training data.
The training settings are listed in the table below.
Each of the ten fine-tuned networks starts from a different distilled network and uses a different tenth of the training compounds for early stopping.
The prediction is the mean of the ten networks.
Cross-validation and the external panel were run with three seeds, and the final model and the atlas use the first of them.

\begin{center}
\begin{tabular}{ll}
  \hline
  Setting & Value \\
  \hline
  Optimizer & Adam \\
  Learning rate & $10^{-3}$ \\
  Learning-rate decay per epoch & 0.96 \\
  Batch size & 32 \\
  Dropout & 0.2 \\
  Maximum number of epochs & 300 \\
  Early stopping & 50 epochs without improvement \\
  Seeds & 210995, 1, 2 \\
  \hline
\end{tabular}
\end{center}

\paragraph{Choice of the distillation set.}
The distilled model was built with two distillation sets, the 38,909 small ChEMBL molecules of Table~S2 after removing 26 that overlap with the external panel (38,883 molecules), and the set of 115,000 molecules described in Section~S1, with all other settings identical.
The rule for choosing between them was fixed before the second model was evaluated: the model with the higher mean cross-validation AUC over the ten splits is used, and the larger set is preferred if the difference is below 0.005.
The mean AUC was 0.899 for the smaller set and 0.901 for the larger set, so the larger set was used.
The AUC on out-of-fold predictions of the training molecules was 0.915 for the smaller set and 0.913 for the larger set, which leads to the same choice under this rule.

\setcounter{table}{1}
\input{si_table_teachers}  %

\begin{figure}[htbp]
  \centering
  \includegraphics[width=\linewidth]{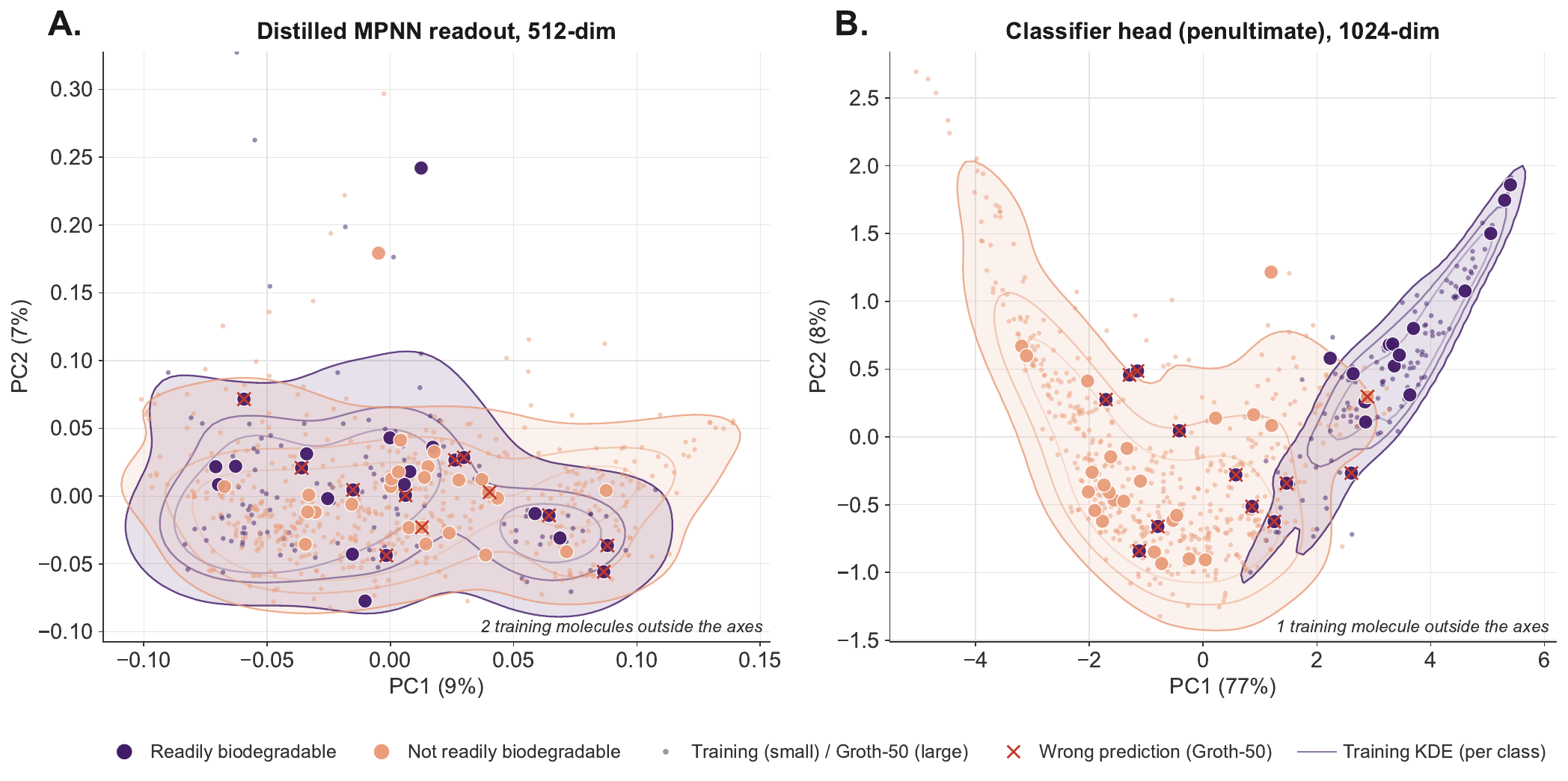}
  \caption{Principal component analysis of two layers of the distilled model. (A) Readout of the message-passing layers, which were trained only to reproduce the description embeddings. (B) Penultimate layer of the classifier after fine-tuning on closed-bottle test labels. Each projection was fitted on the 595 training compounds (small points) and applied to the 50 panel compounds (large points). Colors show the experimental label, and contours show the density of the training compounds in each class. Red crosses mark the 12 panel compounds that the model misclassified. Two training compounds in panel A and one in panel B lie outside the plotted range.}
  \label{fig:si_pca}
\end{figure}

\FloatBarrier
\section*{Section S3. LLM descriptions and zero-shot predictions}
\addcontentsline{toc}{section}{Section S3. LLM descriptions and zero-shot predictions}

\paragraph{Descriptions.}
Gemini~4 Argon (\texttt{gemini-4-argon}) was queried through the batch interface with its default thinking setting.
The closed-bottle compounds were described from the SMILES string, the InChI, or both, and the ChEMBL molecules of the distillation set from the SMILES string.
One closed-bottle compound has no InChI and therefore no description in the InChI set.
Claude Opus~5 (\texttt{claude-opus-5}) was queried through the batch interface with adaptive thinking, which requires the default temperature of 1.
Its system prompt had one additional line that asked for plain text in a single paragraph of at most 120 words, so that the descriptions fit within the input length of the E5-large encoder.
One request in the SMILES set was refused and left without a description.

System prompt:
\begin{quote}\small
You are a computational chemist. Given a molecule and a target molecular property, provide a concise scientific description of the molecule's structural and electronic features that are most relevant to predicting that property. Focus on:\\
- Functional groups and their known influence on the property\\
- Electronic effects (inductive, mesomeric, conjugation)\\
- Steric and geometric factors\\
- Intramolecular interactions (hydrogen bonding, ring strain)\\
- Molecular size, shape, and polarity considerations\\
Be specific to the given property. Do NOT repeat the molecular identifiers. Keep the description to 3-5 sentences.
\end{quote}
User prompt, with the SMILES string, the InChI, or both as identifiers:
\begin{quote}\small
SMILES: \ldots\\
Target property: OECD 301D closed-bottle biodegradability\\
Describe the structural and electronic features of this molecule that are most relevant for predicting its OECD 301D closed-bottle biodegradability.
\end{quote}

\paragraph{Text encoders of the text-only and multimodal models.}
The descriptions were embedded with all-MiniLM-L6-v2, e5-large-v2, and MatSciBERT through the Sentence-Transformers library.
A description that exceeds the input length of an encoder is cut off at the end.
This affects 12--15\% of the Gemini~4 Argon descriptions and 97--99.5\% of the Claude Opus~5 descriptions with MiniLM, and none with the other two encoders.

\begin{center}
\begin{tabular}{lrr}
  \hline
  Encoder & Dimensions & Input length (tokens) \\
  \hline
  all-MiniLM-L6-v2 & 384 & 256 \\
  e5-large-v2 & 1,024 & 512 \\
  MatSciBERT & 768 & 512 \\
  \hline
\end{tabular}
\end{center}

\paragraph{Zero-shot predictions.}
Gemini~4 Argon was queried through the batch interface with its default thinking setting.
The output was constrained to three fields: a binary call, the probability in percent that the compound is readily biodegradable, and a short reasoning.
The predictions for the closed-bottle compounds were generated four times.

System prompt:
\begin{quote}\small
You are an expert environmental chemist specializing in the ready biodegradability of organic compounds. You assess molecules against the OECD 301D Closed Bottle test.

OECD 301D conditions to assume:\\
- Aerobic aqueous medium seeded with a low-density, non-adapted mixed microbial inoculum (e.g. from surface water or secondary effluent).\\
- The test compound is the sole carbon/energy source at low concentration (\textasciitilde 2-10 mg/L).\\
- Biodegradation is followed for 28 days by measuring biochemical oxygen demand (BOD) as dissolved-oxygen depletion, expressed as a percentage of the theoretical oxygen demand (ThOD).\\
- PASS criterion (`readily biodegradable'): reaching 60\% ThOD, with the 60\% level attained within a 10-day window after 10\% degradation.

Treat `biodegradable' = the compound would PASS OECD 301D (be classified readily biodegradable); `not biodegradable' = it would fail (persistent / not readily biodegradable under these stringent conditions).

Base your judgement on established structure-biodegradability principles: presence of readily hydrolyzable or enzymatically labile groups (esters, amides, simple ethers), linear vs. highly branched or quaternary carbon skeletons, aliphatic chain length, degree and type of halogenation, nitro/azo/sulfonate and other xenobiotic substituents, aromaticity and ring fusion/condensation, heteroatom-rich fused heterocycles, molecular size and water solubility, and known environmental recalcitrance of the structural class. Remember that the closed-bottle test is stringent: most structurally complex, halogenated, highly branched, or fused-aromatic xenobiotics fail, while small, linear, oxygenated, naturally-occurring-like molecules tend to pass.

Report probability\_percent as your probability (0-100) that the compound is readily biodegradable (passes 301D), and set biodegradable to true when that probability is at least 50. Keep reasoning to 2-4 sentences grounded in the specific structural features of the molecule.
\end{quote}
User prompt:
\begin{quote}\small
SMILES: \ldots\\
Predict whether this molecule is readily biodegradable under OECD 301D closed-bottle conditions. Provide the binary call, your probability as a percentage, and concise structural reasoning.
\end{quote}

\setcounter{table}{2}
\input{si_table_rules_of_thumb}  %

\setcounter{table}{3}
\input{si_table_description_ablation}  %

\FloatBarrier
\section*{Section S4. Text-only and multimodal models}
\addcontentsline{toc}{section}{Section S4. Text-only and multimodal models}

\paragraph{Fusion.}
The graph representation is the 256-dimensional readout of the D-MPNN pretrained on the MITI-I set, which is kept frozen.
In concatenation fusion, each representation is projected by a linear layer, the projections are concatenated, and a feed-forward network predicts the logit of RB.
In cross-attention fusion, multi-head attention uses the projected graph representation as query and the projected text representation as key and value, and the attention output is added to the graph projection and passed to the feed-forward network.
The hyperparameters of the text-only and the multimodal models were optimized for each split with Optuna (Tables~S5--S7).

\paragraph{Selection of the models in Figure 2A.}
Figure 2A shows one text-only and one multimodal model.
They were chosen among the models with Gemini~4 Argon descriptions, which are 9 text-only models (three inputs and three text encoders) and 18 multimodal models (the same combinations with two fusion methods).
The choice used only the training molecules of each split.
For each model, the AUC was computed on the predictions for training molecules that were held out during training, and the model with the highest mean AUC over the ten splits was chosen.
When two models differed by less than 0.005, the one with the higher MCC was chosen.
The test molecules played no part in the choice.
The two chosen models were trained with three seeds, and the other models in Figure 2B with one seed.

\setcounter{table}{4}
\input{si_table_searches}  %

\setcounter{table}{5}
\input{si_table_search_spaces}  %

\setcounter{table}{6}
\input{si_table_selected_values}  %

\setcounter{table}{7}
\input{si_table_metrics_per_split}  %

\FloatBarrier
\section*{Section S5. Calibration and reliability checks}
\addcontentsline{toc}{section}{Section S5. Calibration and reliability checks}

\paragraph{Calibration.}
The calibrated probability $P_\mathrm{cal}$ is defined by eq~\ref{eq:platt}.
\begin{equation}
  P_\mathrm{cal} = \frac{1}{1 + \exp\left[-\left(a\,\mathrm{logit}(p) + b\right)\right]}
  \label{eq:platt}
\end{equation}
In this equation, $p$ is the mean output of the ten networks, $a$ and $b$ are the fitted parameters, and $\mathrm{logit}(p)$ is the natural logarithm of the odds (eq~\ref{eq:logit}).
\begin{equation}
  \mathrm{logit}(p) = \ln\frac{p}{1 - p}
  \label{eq:logit}
\end{equation}
Before the logit is taken, $p$ is limited to the interval from $10^{-6}$ to $1 - 10^{-6}$.
The parameters $a = 0.9831$ and $b = -1.2207$ were fitted by maximum likelihood on the out-of-fold predictions for the 595 training compounds.
The decision threshold of 0.6534 on the uncalibrated output corresponds to a calibrated probability of 0.355.
For the reliability diagram, each tenth of the training compounds was calibrated with parameters fitted on the other nine tenths.
The tenths are the parts of the training data that the ensemble uses for early stopping.
The expected calibration error (ECE) is defined by eq~\ref{eq:ece}.
\begin{equation}
  \mathrm{ECE} = \sum_{k} \frac{n_k}{N} \left| o_k - \bar{p}_k \right|
  \label{eq:ece}
\end{equation}
In this equation, the $N$ compounds are divided into bins of equal width by the probability that is evaluated, $n_k$ is the number of compounds in bin $k$, $o_k$ is the observed fraction of RB compounds in the bin, and $\bar{p}_k$ is the mean of this probability in the bin.
Ten bins were used for the training compounds and five for the external panel.

\paragraph{Reliability checks.}
A prediction passes the reliability checks when it meets the three conditions in the table below.
The similarity of a compound is its highest Tanimoto similarity to one of the 595 training compounds (eq~\ref{eq:tanimoto}).
\begin{equation}
  T(A, B) = \frac{c}{a + b - c}
  \label{eq:tanimoto}
\end{equation}
In this equation, $a$ and $b$ are the numbers of bits set in the fingerprints of compounds $A$ and $B$, and $c$ is the number of bits set in both.
The fingerprints are extended-connectivity fingerprints with a radius of 2 and 2,048 bits.
The cut-offs were set before the model was trained and were not adjusted to its predictions.

\begin{center}
\begin{tabular}{lll}
  \hline
  Check & Quantity & Condition \\
  \hline
  Probability & Distance of the uncalibrated output from 0.5 & at least 0.3 \\
  Ensemble & Standard deviation of the ten networks & at most 0.15 \\
  Similarity & Similarity to the most similar training compound & at least 0.5 \\
  \hline
\end{tabular}
\end{center}

\setcounter{table}{8}
\input{si_table_reliability_checks}  %

\FloatBarrier
\section*{Section S6. External panel}
\addcontentsline{toc}{section}{Section S6. External panel}

The panel compounds were classified by the final model at the decision threshold of 0.6534 on the uncalibrated output.
This threshold maximizes the MCC on the out-of-fold predictions for the training compounds.
The zero-shot LLM was classified at a threshold of 0.723, set in the same way on its predictions for the training compounds.
For 41 of the 50 panel compounds, the structure used for prediction carries no stereochemical information.
The error bars of the distilled model show the standard deviation of each metric over 20,000 simulations.
In each simulation, the output for each compound was drawn from a normal distribution with the mean and the standard deviation of the ten networks and limited to the interval from 0 to 1, and the set of compounds that pass the reliability checks was kept fixed.
The error bars do not represent the sampling uncertainty of a panel of 50 compounds.
\FloatBarrier
\section*{Section S7. Screening, degradation model, and biodegradability scale}
\addcontentsline{toc}{section}{Section S7. Screening, degradation model, and biodegradability scale}

\paragraph{Libraries.}
Three libraries were screened: the small molecules of ChEMBL~36, the July 2025 release of COCONUT, and a random sample of 200,000 molecules from the Enamine REAL database, release 2026.01.
Only molecules with a molecular weight between 100 and 1,000 were kept.
The structures were converted to canonical isomeric SMILES with RDKit.
Entries that Chemperium cannot process, because they have more than 120 bonds or contain unsupported elements, were not screened.
Each unique structure was predicted once, and the prediction was assigned to every entry with that structure.
The 2,656,875 screened entries correspond to 2,603,552 unique structures.

\begin{center}
\begin{tabular}{lrrr}
  \hline
  Library & Entries & Not processed & Screened \\
  \hline
  ChEMBL~36 & 1,895,269 & 20,815 & 1,874,454 \\
  COCONUT & 657,746 & 75,325 & 582,421 \\
  Enamine REAL & 200,000 & 0 & 200,000 \\
  Total & 2,753,015 & 96,140 & 2,656,875 \\
  \hline
\end{tabular}
\end{center}

\paragraph{Degradation model.}
The degradation model uses the same ten frozen distilled networks as the classifier, with a linear output and a mean squared error loss.
Its target is the measured degradation as a fraction between 0 and 1, and its predictions are limited to this range.
It was trained on the same compounds and with the same settings as the classifier.
In cross-validation, it was compared with a D-MPNN trained on the same target without distillation and with the mean degradation of the training compounds as prediction.
The models were evaluated with the mean absolute error (MAE, eq~\ref{eq:mae}), the root-mean-square error (RMSE, eq~\ref{eq:rmse}), and the coefficient of determination ($R^2$, eq~\ref{eq:r2}).
\begin{equation}
  \mathrm{MAE} = \frac{1}{n} \sum_{i=1}^{n} \left| y_i - \hat{y}_i \right|
  \label{eq:mae}
\end{equation}
\begin{equation}
  \mathrm{RMSE} = \sqrt{\frac{1}{n} \sum_{i=1}^{n} \left( y_i - \hat{y}_i \right)^2}
  \label{eq:rmse}
\end{equation}
\begin{equation}
  R^2 = 1 - \frac{\sum_{i=1}^{n} \left( y_i - \hat{y}_i \right)^2}{\sum_{i=1}^{n} \left( y_i - \bar{y} \right)^2}
  \label{eq:r2}
\end{equation}
In these equations, $n$ is the number of test compounds, $y_i$ is the measured degradation of compound $i$, $\hat{y}_i$ is the predicted degradation, and $\bar{y}$ is the mean measured degradation of the test compounds.
The table below gives the means over the ten splits.

\begin{center}
\begin{tabular}{lrrr}
  \hline
  Model & MAE & RMSE & $R^2$ \\
  \hline
  Distilled degradation model & 0.138 & 0.209 & 0.54 \\
  D-MPNN without distillation & 0.173 & 0.247 & 0.35 \\
  Mean of the training compounds & 0.272 & 0.311 & $-0.02$ \\
  \hline
\end{tabular}
\end{center}

\paragraph{Biodegradability scale.}
The scale assigns one of five classes from the calibrated P(RB) and, below 0.355, from the predicted degradation (table below).
The value of 0.355 is the calibrated equivalent of the decision threshold. This threshold maximizes the MCC on the training data and does not correspond to a 50\% probability of ready biodegradability.
The cut-offs of 0.70, 35\%, and 10\% were chosen by inspection of the cross-validation predictions and then fixed.

\begin{center}
\begin{tabular}{lll}
  \hline
  Class & Calibrated P(RB) & Predicted degradation \\
  \hline
  Very likely RB & at least 0.70 & \\
  Likely RB & 0.355 to 0.70 & \\
  Borderline & below 0.355 & at least 35\% \\
  Partly degradable & below 0.355 & 10\% to 35\% \\
  Very likely NRB & below 0.355 & below 10\% \\
  \hline
\end{tabular}
\end{center}

\begin{figure}[htbp]
  \centering
  \includegraphics[width=3.3in]{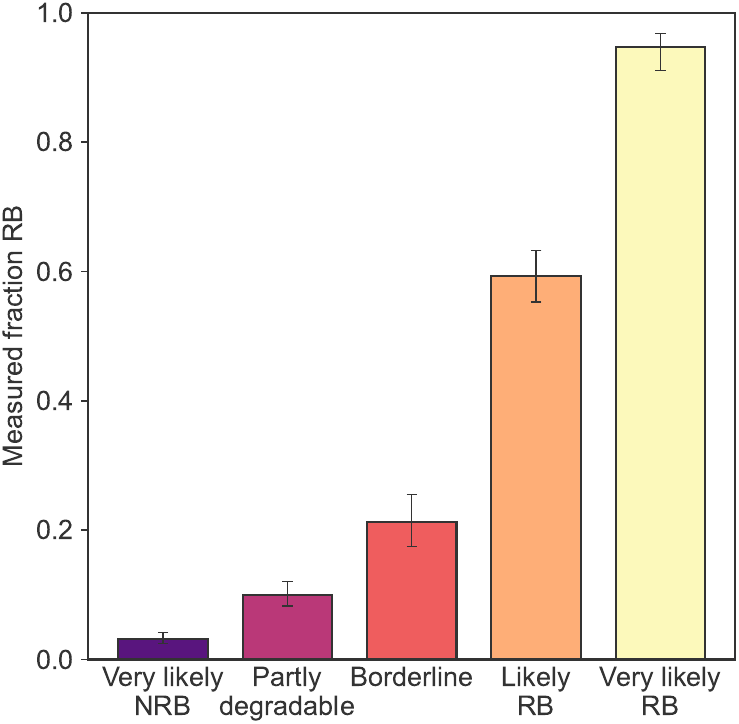}
  \caption{Measured share of readily biodegradable compounds per step of the biodegradability scale. Each cross-validation prediction of the distilled model was assigned to a step of the scale, and the bars show the fraction of compounds in that step that are RB in the closed-bottle test. The predictions were pooled over the ten splits and three seeds (3,738 predictions). Error bars show the 95\% Wilson interval.}
  \label{fig:si_tiers}
\end{figure}

\paragraph{Atlas.}
Each unique structure is represented by the penultimate layer of the first network of the ensemble, a vector of 1,024 dimensions.
The layout was computed with TMAP2,\cite{flores_sepulveda_proteins_2026} which is based on TMAP.\cite{probst_visualization_2020}
It connects each structure to its 20 nearest neighbors by cosine distance, reduces this graph to a minimum spanning tree, and lays out the tree in two dimensions.
The settings are listed in the table below.
The atlas figure shows 500,000 of the 2,603,552 structures, which include all structures that are predicted RB.
A separate tree of 45 structures is not shown.

\begin{center}
\begin{tabular}{ll}
  \hline
  Setting & Value \\
  \hline
  Software & TMAP2 0.2.2 \\
  Distance & cosine \\
  Nearest neighbors & 20 \\
  Layout iterations & 1,000 \\
  Seed & 42 \\
  \hline
\end{tabular}
\end{center}
\FloatBarrier
\section*{Section S8. Software and hardware}
\addcontentsline{toc}{section}{Section S8. Software and hardware}

All models were trained with Chemperium under Python 3.12, with the package versions in the table below.
CheMeleon was fine-tuned with Chemprop.
Cross-validation, the external panel, and the fine-tuning of the final model ran on NVIDIA V100 GPUs, the distillation on A100 GPUs, and the D-MPNN degradation model that was trained without distillation on H100 GPUs.
The screening ran on an NVIDIA RTX A6000 GPU with Chemperium 1.0.5, PyTorch 2.5.1, and RDKit 2026.03.1.

\begin{center}
\begin{tabular}{ll}
  \hline
  Package & Version \\
  \hline
  Chemperium & 1.0.5 \\
  PyTorch & 2.7.1 \\
  RDKit & 2025.09.6 \\
  scikit-learn & 1.6.1 \\
  Optuna & 4.7.0 \\
  transformers & 4.57.1 \\
  Sentence-Transformers & 5.2.3 \\
  Chemprop & 2.2.2 \\
  TMAP2 & 0.2.2 \\
  \hline
\end{tabular}
\end{center}

%% file: si_table_datasets.tex
\begin{table}[htbp]
  \centering
  \caption{Datasets and their roles. RB, readily biodegradable.}
  \label{tab:datasets}
  \small
  \begin{tabular}{p{0.20\linewidth}p{0.26\linewidth}p{0.19\linewidth}p{0.23\linewidth}}
    \hline
    Dataset & Role & Size & Overlap with other sets \tabularnewline
    \hline
    \raggedright Closed-bottle set\cite{olsson_experimental_2024} & \raggedright Labels for cross-validation & \raggedright 629 compounds (135 RB), of which 623 (134 RB) in cross-validation & \raggedright 28 compounds are also in the external panel \tabularnewline
    \raggedright Training set of the final model & \raggedright Training and calibration of the final model & \raggedright 595 compounds (116 RB) & \raggedright The 28 panel compounds were removed \tabularnewline
    \raggedright External panel\cite{groth_predicting_2026} & \raggedright External test & \raggedright 50 compounds (25 RB) & \raggedright Not in the training set of the final model \tabularnewline
    \raggedright Distillation set (ChEMBL~36)\cite{zdrazil_chembl_2024} & \raggedright Distillation & \raggedright 115,000 molecules & \raggedright No closed-bottle or panel compound (Section~S1) \tabularnewline
    \raggedright MITI-I set\cite{yin_prediction_2023} & \raggedright Pretraining of the transfer-learned MPNN and of the graph branch of the multimodal models & \raggedright 1,847 compounds & \raggedright Closed-bottle compounds were removed \tabularnewline
    \raggedright Screening libraries & \raggedright Screening & \raggedright 2,656,875 entries & \raggedright Training compounds were not removed \tabularnewline
    \hline
  \end{tabular}
\end{table}

%% file: si_table_teachers.tex
\begin{table}[htbp]
  \centering
  \caption{Comparison of text encoders as teachers of the distilled model. Each row is a distilled model that was fine-tuned and evaluated in cross-validation on the closed-bottle compounds with three seeds. The models in a block differ only in the text encoder. The distillation set is a curated set of 38,910 small ChEMBL molecules (molecular weight below 200, at most 15 heavy atoms). Gemini~4 Argon returned no description for one molecule, so its block has 38,909. MiniLM is not shown for Gemini~4 Argon because it truncates 12--15\% of the Argon descriptions. AUC and MCC are means over the random splits, the scaffold splits, and all ten splits. The out-of-fold (OOF) AUC is the mean AUC on training-fold predictions only and was used to select the text encoder.}
  \label{tab:teachers}
  \begin{tabular}{llrrrrr}
    \hline
    Descriptions & Text encoder & \multicolumn{3}{c}{AUC} & OOF AUC & MCC \\
     & & random & scaffold & all & all & all \\
    \hline
    Gemini~3 Flash & MiniLM & 0.892 & 0.861 & 0.877 & 0.893 & 0.545 \\
     & E5-large & 0.899 & 0.870 & 0.884 & 0.902 & 0.552 \\
     & Qwen3-Embedding-4B & 0.905 & 0.883 & 0.894 & 0.910 & 0.597 \\
    Gemini~4 Argon & E5-large & 0.905 & 0.877 & 0.891 & 0.908 & 0.553 \\
     & Qwen3-Embedding-4B & 0.910 & 0.893 & 0.901 & 0.915 & 0.595 \\
    \hline
  \end{tabular}
\end{table}

%% file: si_table_rules_of_thumb.tex
\begin{table}[htbp]
  \centering
  \caption{Structural features from the rules of thumb of Boethling et al.\cite{boethling_designing_2007} in the Gemini~4 Argon descriptions of the 629 closed-bottle compounds (SMILES prompt). A feature was assigned to a compound by substructure matching and counted as mentioned when the description contained a term for it. The direction was taken from the sentences that mention the feature, by counting terms that indicate hindered degradation (for example, resist, hinder, stabilize) and terms that indicate promoted degradation (for example, readily, hydrolyze, cleave). Descriptions with equal counts are not listed, so the two directions do not add up to 100\%. Of all 629 compounds, 21.5\% are readily biodegradable (RB).}
  \label{tab:rules_of_thumb}
  \small
  \begin{tabular}{llrrrrr}
    \hline
    Feature & Rule & Compounds & Mentioned & Hindering & Promoting & Measured RB \\
    \hline
    Halogen & hinders & 90 & 100\% & 82\% & 11\% & 1\% \\
    Nitro & hinders & 10 & 100\% & 80\% & 10\% & 0\% \\
    Quaternary carbon & hinders & 18 & 100\% & 50\% & 11\% & 0\% \\
    Tertiary amine & hinders & 41 & 85\% & 43\% & 20\% & 7\% \\
    Arylamino & hinders & 37 & 49\% & 39\% & 22\% & 8\% \\
    Ring heteroatom & hinders & 369 & 71\% & 54\% & 18\% & 12\% \\
    Aliphatic ether & hinders & 54 & 63\% & 26\% & 53\% & 13\% \\
    Ester & promotes & 122 & 100\% & 0\% & 95\% & 16\% \\
    Amide & promotes & 121 & 90\% & 8\% & 76\% & 8\% \\
    Linear alkyl chain ($\geq$4 C) & promotes & 90 & 80\% & 6\% & 81\% & 28\% \\
    Hydroxyl & promotes & 194 & 93\% & 22\% & 58\% & 27\% \\
    Carboxylic acid & promotes & 163 & 95\% & 39\% & 43\% & 22\% \\
    \hline
  \end{tabular}
\end{table}

%% file: si_table_description_ablation.tex
\begin{table}[htbp]
  \centering
  \caption{What the description contributes. A text-only model (E5-large encoder, feed-forward network, three seeds, ten cross-validation splits) was trained on four versions of the text for each closed-bottle compound: the full Gemini~4 Argon description (SMILES and InChI prompt), a description of the structure alone written by the same LLM without any statement on a property (SMILES prompt), the SMILES string itself, and the last sentence of the full description. AUC and MCC are means over the random splits, the scaffold splits, and all ten splits. The difference to the full description is paired over the ten splits. The full descriptions are longer than the structure-only descriptions (median 982 against 661 characters). Of the 629 full descriptions, 560 end with a sentence that contains a judgment, and 519 name degradation or persistence explicitly (keyword rule).}
  \label{tab:description_ablation}
  \begin{tabular}{lrrrrrrr}
    \hline
    Text & \multicolumn{3}{c}{AUC} & \multicolumn{3}{c}{MCC} & $\Delta$AUC \\
     & random & scaffold & all & random & scaffold & all & (splits higher) \\
    \hline
    Full description & 0.906 & 0.899 & 0.903 & 0.593 & 0.562 & 0.578 & \\
    Structure only & 0.861 & 0.846 & 0.853 & 0.516 & 0.464 & 0.490 & $-0.050$ (1/10) \\
    Last sentence only & 0.840 & 0.817 & 0.829 & 0.509 & 0.463 & 0.486 & $-0.074$ (0/10) \\
    SMILES string as text & 0.836 & 0.800 & 0.818 & 0.462 & 0.335 & 0.399 & $-0.085$ (0/10) \\
    \hline
  \end{tabular}
\end{table}

%% file: si_table_searches.tex
\begin{table}[htbp]
  \centering
  \caption{Hyperparameter searches. All searches used Optuna with the tree-structured Parzen estimator and cross-validation within the training compounds. The searches of the D-MPNN, of the feed-forward network of the transfer-learned MPNN, and of the text-only and multimodal models were run for each split separately. The searches for the pretraining on the MITI-I set and for the distillation were each run once. The search spaces are given in Table~S6 and the selected values in Table~S7.}
  \label{tab:searches}
  \begin{tabular}{lrrl}
    \hline
    Model & Trials & Folds & Objective \\
    \hline
    D-MPNN & 100 & 5 & AUC \\
    Transfer-learned MPNN, pretraining & 100 & 5 & AUC \\
    Transfer-learned MPNN, feed-forward network & 100 & 5 & AUC \\
    Text-only models & 50 & 5 & AUC \\
    Multimodal models & 50 & 5 & AUC \\
    Distilled model, distillation & 50 & 5 & Cosine similarity \\
    Distilled model, fine-tuning & \multicolumn{3}{l}{No search, fixed settings (Section~S2)} \\
    \hline
  \end{tabular}
\end{table}

%% file: si_table_search_spaces.tex
\begin{table}[htbp]
  \centering
  \caption{Search spaces of the hyperparameter searches. The first space was used for the D-MPNN and for the pretraining of the transfer-learned MPNN, the second for the feed-forward network of the transfer-learned MPNN and for the text-only models, and the third for the multimodal models with concatenation. A dash indicates that the hyperparameter is not part of the model. Ranges of the L2 penalty and of the learning rate were sampled on a logarithmic scale.}
  \label{tab:search_spaces}
  \small
  \begin{tabular}{p{0.21\linewidth}p{0.23\linewidth}p{0.25\linewidth}p{0.20\linewidth}}
    \hline
    Hyperparameter & D-MPNN & Feed-forward network & Multimodal model \tabularnewline
    \hline
    \raggedright Message-passing steps & \raggedright 3--8 & \raggedright -- & \raggedright -- \tabularnewline
    \raggedright Message size & \raggedright 128, 256, 512, 768, 1,024 & \raggedright -- & \raggedright -- \tabularnewline
    \raggedright Readout size & \raggedright 64, 128, 256, 384, 512 & \raggedright -- & \raggedright -- \tabularnewline
    \raggedright Projection size & \raggedright -- & \raggedright -- & \raggedright 32, 64, 128, 256 \tabularnewline
    \raggedright Feed-forward layers & \raggedright 2--7 & \raggedright 2--7 & \raggedright 1--5 \tabularnewline
    \raggedright Hidden size & \raggedright 128, 256, 500, 750, 1,000 & \raggedright 16, 32, 64, 128, 256, 512, 768, 1,024 & \raggedright 64, 128, 256, 512 \tabularnewline
    \raggedright Dropout & \raggedright 0--0.4 & \raggedright 0--0.4 & \raggedright 0--0.5 \tabularnewline
    \raggedright L2 penalty & \raggedright $10^{-8}$--$10^{-3}$ & \raggedright $10^{-8}$--$10^{-3}$ & \raggedright $10^{-8}$--$10^{-2}$ \tabularnewline
    \raggedright Initial learning rate & \raggedright $10^{-5}$--$5\times10^{-3}$ & \raggedright $10^{-5}$--$5\times10^{-3}$ & \raggedright $10^{-5}$--$10^{-2}$ \tabularnewline
    \raggedright Learning-rate decay per epoch & \raggedright 0.90--0.99 & \raggedright 0.90--0.99 & \raggedright 0.9--0.999 \tabularnewline
    \raggedright Batch size & \raggedright 32, 64, 128, 256 & \raggedright 2, 4, 8, 16, 32, 64, 128, 256 & \raggedright 32, 64, 128, 256 \tabularnewline
    \raggedright Activation & \raggedright LeakyReLU, ReLU, ELU, GELU & \raggedright LeakyReLU, ReLU, ELU, SELU, swish & \raggedright ReLU, LeakyReLU, swish, ELU \tabularnewline
    \raggedright Activation of the message-passing layers & \raggedright ReLU, LeakyReLU, ELU & \raggedright -- & \raggedright -- \tabularnewline
    \raggedright Batch normalization & \raggedright yes or no & \raggedright no & \raggedright -- \tabularnewline
    \hline
  \end{tabular}
\end{table}

%% file: si_table_selected_values.tex
\begin{table}[htbp]
  \centering
  \caption{Hyperparameters selected in the searches for each split. Steps is the number of message-passing steps, message and readout the sizes of the messages and of the readout, layers the number of feed-forward layers, L2 the weight of the L2 penalty, and decay the factor by which the learning rate is multiplied after each epoch. Message act.\ is the activation function of the message-passing layers, and BN indicates batch normalization. The text-only and the multimodal model are the models with Gemini~4 Argon descriptions and the E5-large encoder that are compared with the other models.}
  \label{tab:selected_values}
  \scriptsize
  \setlength{\tabcolsep}{3pt}
  \resizebox{\linewidth}{!}{%
  \begin{tabular}{lrrrrrrrrrrrrr}
    \hline
    \multicolumn{14}{l}{\textit{D-MPNN, and pretraining of the transfer-learned MPNN on the MITI-I set (last row)}} \\
    Split & Steps & Message & Readout & Layers & Hidden size & Dropout & L2 & Learning rate & Decay & Batch size & Activation & Message act. & BN \\
    \hline
    Random 1 & 4 & 256 & 384 & 6 & 750 & 0 & $2.9\times10^{-7}$ & $3.4\times10^{-4}$ & 0.96 & 32 & GELU & ELU & no \\
    Random 2 & 4 & 128 & 128 & 3 & 500 & 0.15 & $3.46\times10^{-5}$ & $1.07\times10^{-3}$ & 0.99 & 32 & LeakyReLU & ReLU & no \\
    Random 3 & 6 & 256 & 256 & 3 & 500 & 0.05 & $9.09\times10^{-8}$ & $6.72\times10^{-5}$ & 0.96 & 64 & GELU & LeakyReLU & no \\
    Random 4 & 7 & 1,024 & 128 & 3 & 500 & 0 & $5.26\times10^{-5}$ & $5.85\times10^{-5}$ & 0.97 & 64 & ReLU & LeakyReLU & no \\
    Random 5 & 6 & 768 & 512 & 4 & 128 & 0.1 & $6.4\times10^{-7}$ & $4.91\times10^{-4}$ & 0.96 & 128 & LeakyReLU & ELU & no \\
    Scaffold 1 & 4 & 128 & 512 & 2 & 1,000 & 0.15 & $3.29\times10^{-6}$ & $1.43\times10^{-4}$ & 0.94 & 32 & ReLU & ELU & no \\
    Scaffold 2 & 6 & 768 & 512 & 4 & 256 & 0.3 & $1.24\times10^{-6}$ & $5.01\times10^{-4}$ & 0.9 & 32 & GELU & ELU & no \\
    Scaffold 3 & 4 & 512 & 384 & 4 & 500 & 0.25 & $2.61\times10^{-6}$ & $1.03\times10^{-4}$ & 0.96 & 32 & ReLU & ELU & no \\
    Scaffold 4 & 5 & 128 & 384 & 5 & 500 & 0.1 & $1.13\times10^{-6}$ & $2.87\times10^{-5}$ & 0.99 & 32 & ReLU & LeakyReLU & yes \\
    Scaffold 5 & 5 & 512 & 256 & 3 & 500 & 0.1 & $3.83\times10^{-4}$ & $1.81\times10^{-4}$ & 0.99 & 64 & LeakyReLU & ELU & no \\
    Pretraining & 8 & 256 & 256 & 2 & 128 & 0 & $7.38\times10^{-7}$ & $5.56\times10^{-4}$ & 0.92 & 64 & LeakyReLU & ELU & yes \\
    \hline
  \end{tabular}}

  \vspace{1ex}

  \begin{tabular}{lrrrrrrrr}
    \hline
    \multicolumn{9}{l}{\textit{Transfer-learned MPNN, feed-forward network}} \\
    Split & Layers & Hidden size & Dropout & L2 & Learning rate & Decay & Batch size & Activation \\
    \hline
    Random 1 & 3 & 1,024 & 0.15 & $6.08\times10^{-6}$ & $4\times10^{-4}$ & 0.96 & 16 & SELU \\
    Random 2 & 3 & 1,024 & 0.05 & $7.04\times10^{-4}$ & $1.93\times10^{-3}$ & 0.98 & 32 & swish \\
    Random 3 & 5 & 512 & 0 & $1.11\times10^{-6}$ & $2.06\times10^{-3}$ & 0.98 & 64 & SELU \\
    Random 4 & 4 & 1,024 & 0 & $2.9\times10^{-6}$ & $6.58\times10^{-4}$ & 0.98 & 16 & ReLU \\
    Random 5 & 4 & 512 & 0 & $1.73\times10^{-4}$ & $1.24\times10^{-3}$ & 0.99 & 16 & SELU \\
    Scaffold 1 & 5 & 1,024 & 0 & $4.06\times10^{-4}$ & $1.68\times10^{-4}$ & 0.99 & 32 & SELU \\
    Scaffold 2 & 7 & 256 & 0.1 & $1.35\times10^{-4}$ & $3.03\times10^{-4}$ & 0.99 & 32 & ReLU \\
    Scaffold 3 & 7 & 512 & 0.15 & $2.67\times10^{-6}$ & $6.59\times10^{-4}$ & 0.99 & 16 & ELU \\
    Scaffold 4 & 6 & 768 & 0.1 & $3.27\times10^{-5}$ & $9.45\times10^{-4}$ & 0.98 & 16 & swish \\
    Scaffold 5 & 7 & 512 & 0.1 & $2.49\times10^{-6}$ & $3.05\times10^{-3}$ & 0.96 & 32 & LeakyReLU \\
    \hline
  \end{tabular}

  \vspace{1ex}

  \begin{tabular}{lrrrrrrrr}
    \hline
    \multicolumn{9}{l}{\textit{Text-only model}} \\
    Split & Layers & Hidden size & Dropout & L2 & Learning rate & Decay & Batch size & Activation \\
    \hline
    Random 1 & 5 & 512 & 0.15 & $5.18\times10^{-6}$ & $1.29\times10^{-3}$ & 0.95 & 4 & LeakyReLU \\
    Random 2 & 5 & 256 & 0.2 & $3.77\times10^{-5}$ & $1.54\times10^{-3}$ & 0.97 & 8 & SELU \\
    Random 3 & 5 & 128 & 0.35 & $2.77\times10^{-4}$ & $4.85\times10^{-3}$ & 0.99 & 32 & SELU \\
    Random 4 & 6 & 512 & 0.15 & $3.72\times10^{-4}$ & $3.1\times10^{-4}$ & 0.99 & 2 & ELU \\
    Random 5 & 3 & 1,024 & 0.4 & $6.56\times10^{-4}$ & $1.08\times10^{-3}$ & 0.93 & 4 & swish \\
    Scaffold 1 & 3 & 1,024 & 0.4 & $7.88\times10^{-5}$ & $1.21\times10^{-4}$ & 0.96 & 2 & ELU \\
    Scaffold 2 & 6 & 64 & 0.15 & $6.64\times10^{-6}$ & $1.85\times10^{-3}$ & 0.96 & 16 & SELU \\
    Scaffold 3 & 4 & 768 & 0.15 & $8.34\times10^{-8}$ & $1.12\times10^{-4}$ & 0.95 & 16 & ELU \\
    Scaffold 4 & 4 & 768 & 0.35 & $1.52\times10^{-4}$ & $3.06\times10^{-4}$ & 0.99 & 2 & ELU \\
    Scaffold 5 & 2 & 1,024 & 0.4 & $6.56\times10^{-4}$ & $1.32\times10^{-3}$ & 0.93 & 4 & swish \\
    \hline
  \end{tabular}

  \vspace{1ex}

  \begin{tabular}{lrrrrrrrrr}
    \hline
    \multicolumn{10}{l}{\textit{Multimodal model}} \\
    Split & Projection size & Layers & Hidden size & Dropout & L2 & Learning rate & Decay & Batch size & Activation \\
    \hline
    Random 1 & 32 & 2 & 512 & 0 & $1.23\times10^{-4}$ & $2.46\times10^{-3}$ & 0.989 & 32 & swish \\
    Random 2 & 128 & 1 & 128 & 0.2 & $1.32\times10^{-7}$ & $8\times10^{-3}$ & 0.982 & 32 & swish \\
    Random 3 & 256 & 2 & 512 & 0 & $5.91\times10^{-6}$ & $6.67\times10^{-3}$ & 0.957 & 32 & swish \\
    Random 4 & 128 & 3 & 256 & 0.25 & $7.18\times10^{-5}$ & $2.25\times10^{-3}$ & 0.95 & 32 & ELU \\
    Random 5 & 128 & 2 & 256 & 0 & $7.24\times10^{-6}$ & $4.96\times10^{-3}$ & 0.962 & 64 & LeakyReLU \\
    Scaffold 1 & 64 & 1 & 512 & 0.3 & $1.3\times10^{-5}$ & $5.8\times10^{-3}$ & 0.978 & 32 & ELU \\
    Scaffold 2 & 128 & 1 & 256 & 0.35 & $2.91\times10^{-8}$ & $8.82\times10^{-3}$ & 0.992 & 32 & swish \\
    Scaffold 3 & 128 & 1 & 128 & 0 & $1.6\times10^{-7}$ & $7.33\times10^{-3}$ & 0.942 & 32 & swish \\
    Scaffold 4 & 64 & 1 & 128 & 0.2 & $9.83\times10^{-6}$ & $8.88\times10^{-3}$ & 0.952 & 32 & swish \\
    Scaffold 5 & 256 & 1 & 512 & 0 & $2.55\times10^{-7}$ & $6.49\times10^{-3}$ & 0.957 & 32 & swish \\
    \hline
  \end{tabular}
\end{table}

%% file: si_table_metrics_per_split.tex
\begin{table}[htbp]
  \centering
  \caption{Performance of all models on each test fold of the random and scaffold splits (623 compounds). Sensitivity is the share of RB compounds that are predicted RB, specificity the share of NRB compounds that are predicted NRB, and balanced accuracy the mean of the two. All metrics except the AUC are taken at the decision threshold, which was set on the training compounds of the fold. The values of the D-MPNN, the transfer-learned MPNN, the text-only, the multimodal, and the distilled model are means of three seeds, those of Morgan+RF and CheMeleon come from one ensemble of five seeds, and those of the zero-shot LLM are means of four runs. The last two rows give the number of compounds and of RB compounds in each test fold.}
  \label{tab:metrics_per_split}
  \footnotesize
  \begin{tabular}{lrrrrrrrrrr}
    \hline
     & \multicolumn{5}{c}{Random split} & \multicolumn{5}{c}{Scaffold split} \\
    Model & 1 & 2 & 3 & 4 & 5 & 1 & 2 & 3 & 4 & 5 \\
    \hline
    \multicolumn{11}{l}{\textit{AUC}} \\
    Morgan+RF & 0.802 & 0.903 & 0.809 & 0.788 & 0.831 & 0.789 & 0.686 & 0.802 & 0.671 & 0.899 \\
    CheMeleon & 0.830 & 0.955 & 0.900 & 0.858 & 0.858 & 0.909 & 0.764 & 0.792 & 0.892 & 0.891 \\
    D-MPNN & 0.820 & 0.924 & 0.886 & 0.881 & 0.855 & 0.890 & 0.689 & 0.859 & 0.787 & 0.840 \\
    Transfer-learned MPNN & 0.844 & 0.916 & 0.875 & 0.869 & 0.839 & 0.900 & 0.679 & 0.847 & 0.860 & 0.847 \\
    Text-only & 0.891 & 0.951 & 0.920 & 0.907 & 0.866 & 0.921 & 0.836 & 0.898 & 0.915 & 0.933 \\
    Multimodal & 0.889 & 0.951 & 0.932 & 0.905 & 0.874 & 0.927 & 0.768 & 0.913 & 0.931 & 0.934 \\
    Zero-shot LLM & 0.885 & 0.922 & 0.932 & 0.898 & 0.933 & 0.911 & 0.856 & 0.879 & 0.926 & 0.967 \\
    Distilled model & 0.880 & 0.941 & 0.953 & 0.890 & 0.879 & 0.946 & 0.791 & 0.912 & 0.913 & 0.909 \\
    \multicolumn{11}{l}{\textit{MCC}} \\
    Morgan+RF & 0.511 & 0.525 & 0.387 & 0.456 & 0.433 & 0.413 & 0.139 & 0.359 & 0.164 & 0.605 \\
    CheMeleon & 0.354 & 0.584 & 0.615 & 0.557 & 0.496 & 0.586 & 0.204 & 0.325 & 0.536 & 0.530 \\
    D-MPNN & 0.366 & 0.670 & 0.581 & 0.603 & 0.526 & 0.535 & 0.240 & 0.364 & 0.293 & 0.360 \\
    Transfer-learned MPNN & 0.531 & 0.667 & 0.546 & 0.419 & 0.534 & 0.653 & 0.258 & 0.320 & 0.479 & 0.582 \\
    Text-only & 0.619 & 0.721 & 0.583 & 0.608 & 0.457 & 0.577 & 0.401 & 0.541 & 0.661 & 0.663 \\
    Multimodal & 0.598 & 0.690 & 0.580 & 0.653 & 0.466 & 0.585 & 0.334 & 0.564 & 0.670 & 0.615 \\
    Zero-shot LLM & 0.472 & 0.515 & 0.629 & 0.505 & 0.613 & 0.514 & 0.403 & 0.407 & 0.629 & 0.677 \\
    Distilled model & 0.593 & 0.792 & 0.792 & 0.602 & 0.520 & 0.704 & 0.385 & 0.429 & 0.676 & 0.494 \\
    \multicolumn{11}{l}{\textit{Sensitivity}} \\
    Morgan+RF & 0.630 & 0.444 & 0.704 & 0.692 & 0.519 & 0.688 & 0.167 & 0.400 & 0.197 & 0.786 \\
    CheMeleon & 0.481 & 0.963 & 0.741 & 0.769 & 0.444 & 0.875 & 0.222 & 0.320 & 0.902 & 0.714 \\
    D-MPNN & 0.395 & 0.815 & 0.704 & 0.756 & 0.704 & 0.479 & 0.222 & 0.400 & 0.372 & 0.381 \\
    Transfer-learned MPNN & 0.654 & 0.753 & 0.704 & 0.526 & 0.617 & 0.750 & 0.389 & 0.360 & 0.404 & 0.619 \\
    Text-only & 0.691 & 0.802 & 0.852 & 0.744 & 0.531 & 0.708 & 0.370 & 0.720 & 0.781 & 0.714 \\
    Multimodal & 0.605 & 0.741 & 0.741 & 0.821 & 0.457 & 0.688 & 0.370 & 0.707 & 0.803 & 0.690 \\
    Zero-shot LLM & 0.713 & 0.565 & 0.898 & 0.837 & 0.889 & 0.922 & 0.708 & 0.470 & 0.934 & 1.000 \\
    Distilled model & 0.630 & 0.765 & 0.815 & 0.679 & 0.593 & 0.646 & 0.333 & 0.347 & 0.716 & 0.524 \\
    \multicolumn{11}{l}{\textit{Specificity}} \\
    Morgan+RF & 0.888 & 0.970 & 0.745 & 0.816 & 0.896 & 0.803 & 0.936 & 0.916 & 0.918 & 0.896 \\
    CheMeleon & 0.867 & 0.737 & 0.898 & 0.847 & 0.958 & 0.829 & 0.936 & 0.937 & 0.687 & 0.883 \\
    D-MPNN & 0.922 & 0.896 & 0.895 & 0.884 & 0.858 & 0.965 & 0.950 & 0.919 & 0.882 & 0.935 \\
    Transfer-learned MPNN & 0.888 & 0.909 & 0.861 & 0.884 & 0.906 & 0.925 & 0.872 & 0.912 & 0.964 & 0.944 \\
    Text-only & 0.922 & 0.929 & 0.813 & 0.891 & 0.903 & 0.904 & 0.954 & 0.860 & 0.887 & 0.948 \\
    Multimodal & 0.946 & 0.939 & 0.867 & 0.884 & 0.941 & 0.917 & 0.926 & 0.877 & 0.882 & 0.935 \\
    Zero-shot LLM & 0.811 & 0.904 & 0.811 & 0.760 & 0.812 & 0.734 & 0.790 & 0.905 & 0.752 & 0.844 \\
    Distilled model & 0.932 & 0.976 & 0.963 & 0.918 & 0.910 & 0.978 & 0.961 & 0.968 & 0.923 & 0.939 \\
    \multicolumn{11}{l}{\textit{Balanced accuracy}} \\
    Morgan+RF & 0.759 & 0.707 & 0.724 & 0.754 & 0.707 & 0.745 & 0.551 & 0.658 & 0.558 & 0.841 \\
    CheMeleon & 0.674 & 0.850 & 0.819 & 0.808 & 0.701 & 0.852 & 0.579 & 0.628 & 0.794 & 0.799 \\
    D-MPNN & 0.658 & 0.855 & 0.799 & 0.820 & 0.781 & 0.722 & 0.586 & 0.660 & 0.627 & 0.658 \\
    Transfer-learned MPNN & 0.771 & 0.831 & 0.782 & 0.705 & 0.762 & 0.838 & 0.631 & 0.636 & 0.684 & 0.781 \\
    Text-only & 0.807 & 0.866 & 0.832 & 0.817 & 0.717 & 0.806 & 0.662 & 0.790 & 0.834 & 0.831 \\
    Multimodal & 0.775 & 0.840 & 0.804 & 0.852 & 0.699 & 0.802 & 0.648 & 0.792 & 0.843 & 0.813 \\
    Zero-shot LLM & 0.762 & 0.734 & 0.855 & 0.798 & 0.851 & 0.828 & 0.749 & 0.688 & 0.843 & 0.922 \\
    Distilled model & 0.781 & 0.871 & 0.889 & 0.799 & 0.751 & 0.812 & 0.647 & 0.658 & 0.819 & 0.732 \\
    \hline
    Compounds & 125 & 126 & 125 & 124 & 123 & 92 & 112 & 120 & 208 & 91 \\
    RB compounds & 27 & 27 & 27 & 26 & 27 & 16 & 18 & 25 & 61 & 14 \\
    \hline
  \end{tabular}
\end{table}

%% file: si_table_reliability_checks.tex
\begin{table}[htbp]
  \centering
  \caption{Evaluation of the three quantitative reliability checks on the cross-validation predictions of the distilled model (1,246 test predictions from the random and scaffold splits, three-seed mean, overall accuracy 88\%). A prediction passes the probability check when the predicted probability is at most 0.2 or at least 0.8, the ensemble check when the standard deviation of the ten ensemble members is at most 0.15, and the similarity check when the Tanimoto similarity to the most similar training compound is at least 0.5. The cut-offs were set on an earlier model and were not adjusted to these predictions.}
  \label{tab:reliability_checks}
  \begin{tabular}{lrrr}
    \hline
    Predictions & Share & Accuracy & Accuracy of the rest \\
    \hline
    \multicolumn{4}{l}{\textit{Each check alone}} \\
    Probability check passed & 65\% & 94.2\% & 76.5\% \\
    Ensemble check passed & 80\% & 91.2\% & 74.9\% \\
    Similarity check passed & 49\% & 91.3\% & 85.0\% \\
    \multicolumn{4}{l}{\textit{Number of checks passed}} \\
    None & 12\% & 66.4\% & \\
    One & 14\% & 81.6\% & \\
    Two & 43\% & 91.0\% & \\
    Three (reliability gate) & 32\% & 94.9\% & 84.8\% \\
    \multicolumn{4}{l}{\textit{Two checks combined}} \\
    Probability and similarity & 32\% & 94.7\% & 84.9\% \\
    Probability and ensemble & 64\% & 94.4\% & 76.6\% \\
    Ensemble and similarity & 41\% & 91.9\% & 85.3\% \\
    \hline
  \end{tabular}
\end{table}

%% file: main.bbl
\begin{thebibliography}{70}
\providecommand{\natexlab}[1]{#1}
\providecommand{\url}[1]{\texttt{#1}}
\expandafter\ifx\csname urlstyle\endcsname\relax
  \providecommand{\doi}[1]{doi: #1}\else
  \providecommand{\doi}{doi: \begingroup \urlstyle{rm}\Url}\fi

\bibitem[Kolpin et~al.(2002)Kolpin, Furlong, Meyer, Thurman, Zaugg, Barber, and
  Buxton]{kolpin_pharmaceuticals_2002}
Dana~W. Kolpin, Edward~T. Furlong, Michael~T. Meyer, E.~Michael Thurman,
  Steven~D. Zaugg, Larry~B. Barber, and Herbert~T. Buxton.
\newblock Pharmaceuticals, hormones, and other organic wastewater contaminants
  in {U.S.} streams, 1999--2000: A national reconnaissance.
\newblock \emph{Environmental Science \& Technology}, 36\penalty0 (6):\penalty0
  1202--1211, 2002.
\newblock \doi{10.1021/es011055j}.
\newblock URL \url{https://doi.org/10.1021/es011055j}.

\bibitem[{aus der Beek} et~al.(2016){aus der Beek}, Weber, Bergmann, Hickmann,
  Ebert, Hein, and K{\"u}ster]{aus_der_beek_pharmaceuticals_2016}
Tim {aus der Beek}, Frank-Andreas Weber, Axel Bergmann, Silke Hickmann, Ina
  Ebert, Arne Hein, and Anette K{\"u}ster.
\newblock Pharmaceuticals in the environment---global occurrences and
  perspectives.
\newblock \emph{Environmental Toxicology and Chemistry}, 35\penalty0
  (4):\penalty0 823--835, 2016.
\newblock \doi{10.1002/etc.3339}.

\bibitem[Wilkinson et~al.(2022)Wilkinson, Boxall, Kolpin, Leung, Lai,
  Galbán-Malagón, Adell, Mondon, Metian, Marchant, Bouzas-Monroy,
  Cuni-Sanchez, Coors, Carriquiriborde, Rojo, Gordon, Cara, Moermond, Luarte,
  Petrosyan, Perikhanyan, Mahon, McGurk, Hofmann, Kormoker, Iniguez,
  Guzman-Otazo, Tavares, Gildasio De~Figueiredo, Razzolini, Dougnon, Gbaguidi,
  Traoré, Blais, Kimpe, Wong, Wong, Ntchantcho, Pizarro, Ying, Chen, Páez,
  Martínez-Lara, Otamonga, Poté, Ifo, Wilson, Echeverría-Sáenz,
  Udikovic-Kolic, Milakovic, Fatta-Kassinos, Ioannou-Ttofa, Belušová,
  Vymazal, Cárdenas-Bustamante, Kassa, Garric, Chaumot, Gibba, Kunchulia,
  Seidensticker, Lyberatos, Halldórsson, Melling, Shashidhar, Lamba, Nastiti,
  Supriatin, Pourang, Abedini, Abdullah, Gharbia, Pilla, Chefetz, Topaz, Yao,
  Aubakirova, Beisenova, Olaka, Mulu, Chatanga, Ntuli, Blama, Sherif, Aris,
  Looi, Niang, Traore, Oldenkamp, Ogunbanwo, Ashfaq, Iqbal, Abdeen, O’Dea,
  Morales-Saldaña, Custodio, De~La~Cruz, Navarrete, Carvalho, Gogra, Koroma,
  Cerkvenik-Flajs, Gombač, Thwala, Choi, Kang, Ladu, Rico, Amerasinghe, Sobek,
  Horlitz, Zenker, King, Jiang, Kariuki, Tumbo, Tezel, Onay, Lejju, Vystavna,
  Vergeles, Heinzen, Pérez-Parada, Sims, Figy, Good, and
  Teta]{wilkinson_pharmaceutical_2022}
John~L. Wilkinson et~al.
\newblock Pharmaceutical pollution of the world’s rivers.
\newblock \emph{Proceedings of the National Academy of Sciences}, 119\penalty0
  (8):\penalty0 e2113947119, February 2022.
\newblock \doi{10.1073/pnas.2113947119}.
\newblock URL \url{https://pnas.org/doi/10.1073/pnas.2113947119}.

\bibitem[Brodin et~al.(2013)Brodin, Fick, Jonsson, and
  Klaminder]{brodin_dilute_2013}
T.~Brodin, J.~Fick, M.~Jonsson, and J.~Klaminder.
\newblock Dilute concentrations of a psychiatric drug alter behavior of fish
  from natural populations.
\newblock \emph{Science}, 339\penalty0 (6121):\penalty0 814--815, 2013.
\newblock \doi{10.1126/science.1226850}.
\newblock URL \url{https://doi.org/10.1126/science.1226850}.

\bibitem[Kidd et~al.(2007)Kidd, Blanchfield, Mills, Palace, Evans, Lazorchak,
  and Flick]{kidd_collapse_2007}
Karen~A. Kidd, Paul~J. Blanchfield, Kenneth~H. Mills, Vince~P. Palace,
  Robert~E. Evans, James~M. Lazorchak, and Robert~W. Flick.
\newblock Collapse of a fish population after exposure to a synthetic estrogen.
\newblock \emph{Proceedings of the National Academy of Sciences}, 104\penalty0
  (21):\penalty0 8897--8901, 2007.
\newblock \doi{10.1073/pnas.0609568104}.
\newblock URL \url{https://doi.org/10.1073/pnas.0609568104}.

\bibitem[Larsson and Flach(2022)]{larsson_antibiotic_2022}
D.~G.~Joakim Larsson and Carl-Fredrik Flach.
\newblock Antibiotic resistance in the environment.
\newblock \emph{Nature Reviews Microbiology}, 20\penalty0 (5):\penalty0
  257--269, 2022.
\newblock \doi{10.1038/s41579-021-00649-x}.

\bibitem[{European Parliament and Council of the European
  Union}(2024)]{european_parliament_directive_2024}
{European Parliament and Council of the European Union}.
\newblock Directive ({EU}) 2024/3019 of the {European} {Parliament} and of the
  {Council} of 27 {November} 2024 concerning urban wastewater treatment
  (recast).
\newblock Official Journal of the European Union, L series, 12.12.2024, 2024.
\newblock URL \url{http://data.europa.eu/eli/dir/2024/3019/oj}.

\bibitem[Kümmerer et~al.(2019)Kümmerer, Dionysiou, Olsson, and
  Fatta-Kassinos]{kummerer_reducing_2019}
Klaus Kümmerer, Dionysios~D. Dionysiou, Oliver Olsson, and Despo
  Fatta-Kassinos.
\newblock Reducing aquatic micropollutants -- {Increasing} the focus on input
  prevention and integrated emission management.
\newblock \emph{Science of the Total Environment}, 652:\penalty0 836--850,
  2019.
\newblock \doi{10.1016/j.scitotenv.2018.10.219}.
\newblock URL \url{https://doi.org/10.1016/j.scitotenv.2018.10.219}.

\bibitem[Kümmerer(2007)]{kummerer_sustainable_2007}
Klaus Kümmerer.
\newblock Sustainable from the very beginning: Rational design of molecules by
  life cycle engineering as an important approach for green pharmacy and green
  chemistry.
\newblock \emph{Green Chemistry}, 9\penalty0 (8):\penalty0 899--907, 2007.
\newblock \doi{10.1039/b618298b}.
\newblock URL \url{https://doi.org/10.1039/b618298b}.

\bibitem[Kümmerer(2012)]{kummerer_drugs_2012}
Klaus Kümmerer.
\newblock Drugs.
\newblock In Robert Boethling and Adelina Voutchkova, editors, \emph{Handbook
  of Green Chemistry, Volume 9: Designing Safer Chemicals}, pages 251--279.
  Wiley-VCH, Weinheim, 2012.
\newblock \doi{10.1002/9783527628698.hgc103}.
\newblock URL \url{https://doi.org/10.1002/9783527628698.hgc103}.

\bibitem[{European Commission}(2022)]{european_commission_commission_2022}
{European Commission}.
\newblock Commission recommendation ({EU}) 2022/2510 of 8 {December} 2022
  establishing a {European} assessment framework for `safe and sustainable by
  design' chemicals and materials.
\newblock Official Journal of the European Union, L 325, 20.12.2022, 2022.
\newblock URL \url{http://data.europa.eu/eli/reco/2022/2510/oj}.

\bibitem[Garmendia~Aguirre et~al.(2025)Garmendia~Aguirre, Abbate, Bracalente,
  Mancini, Cappucci, Tosches, Rasmussen, Sokull-Kluettgen, Rauscher, and
  Sala]{garmendia_aguirre_safe_2025}
I.~Garmendia~Aguirre, E.~Abbate, G.~Bracalente, L.~Mancini, G.~M. Cappucci,
  D.~Tosches, K.~Rasmussen, B.~Sokull-Kluettgen, H.~Rauscher, and S.~Sala.
\newblock \emph{Safe and Sustainable by Design Chemicals and Materials --
  {Revised} Framework (2025)}.
\newblock Publications Office of the European Union, Luxembourg, 2025.
\newblock \doi{10.2760/5103785}.

\bibitem[{European Medicines
  Agency}(2024)]{european_medicines_agency_guideline_2024}
{European Medicines Agency}.
\newblock Guideline on the environmental risk assessment of medicinal products
  for human use, {EMEA/CHMP/SWP/4447/00 Rev.~1}.
\newblock European Medicines Agency, Amsterdam, 2024.
\newblock URL
  \url{https://www.ema.europa.eu/en/documents/scientific-guideline/guideline-environmental-risk-assessment-medicinal-products-human-use-revision-1_en.pdf}.

\bibitem[Kümmerer(2010)]{kummerer_pharmaceuticals_2010}
Klaus Kümmerer.
\newblock Pharmaceuticals in the {Environment}.
\newblock \emph{Annual Review of Environment and Resources}, 35:\penalty0
  57--75, 2010.
\newblock \doi{10.1146/annurev-environ-052809-161223}.
\newblock URL \url{https://doi.org/10.1146/annurev-environ-052809-161223}.

\bibitem[Coll et~al.(2023)Coll, Fenner, and Screpanti]{coll_early_2023}
Claudia Coll, Kathrin Fenner, and Claudio Screpanti.
\newblock Early {Assessment} of {Biodegradability} of {Small} {Molecules} to
  {Support} the {Chemical} {Design} in {Agro} \& {Pharma} {R}\&{D}.
\newblock \emph{CHIMIA}, 77\penalty0 (11):\penalty0 742--749, November 2023.
\newblock \doi{10.2533/chimia.2023.742}.
\newblock URL \url{https://www.chimia.ch/chimia/article/view/2023_742}.

\bibitem[Puhlmann et~al.(2024)Puhlmann, Vidaurre, and
  Kümmerer]{puhlmann_designing_2024}
Neele Puhlmann, Rodrigo Vidaurre, and Klaus Kümmerer.
\newblock Designing greener active pharmaceutical ingredients: {Insights} from
  pharmaceutical industry into drug discovery and development.
\newblock \emph{European Journal of Pharmaceutical Sciences}, 192:\penalty0
  106614, January 2024.
\newblock \doi{10.1016/j.ejps.2023.106614}.
\newblock URL
  \url{https://linkinghub.elsevier.com/retrieve/pii/S0928098723002440}.

\bibitem[{OECD}(1992)]{oecd_test_1992}
{OECD}.
\newblock \emph{Test {No}. 301: {Ready} {Biodegradability}}.
\newblock {OECD} {Guidelines} for the {Testing} of {Chemicals}, {Section} 3.
  OECD, July 1992.
\newblock ISBN 978-92-64-07034-9.
\newblock \doi{10.1787/9789264070349-en}.
\newblock URL
  \url{https://www.oecd.org/en/publications/test-no-301-ready-biodegradability_9789264070349-en.html}.

\bibitem[Seal et~al.(2025)Seal, Mahale, García-Ortegón, Joshi,
  Hosseini-Gerami, Beatson, Greenig, Shekhar, Patra, Weis, Mehrjou, Badré,
  Paisley, Lowe, Singh, Shah, Johannesson, Williams, Rouquie, Clevert, Schwab,
  Richmond, Nicolaou, Gonzalez, Naven, Schramm, Vidler, Mansouri, Walters,
  Wilk, Spjuth, Carpenter, and Bender]{seal_machine_2025}
Srijit Seal et~al.
\newblock Machine {Learning} for {Toxicity} {Prediction} {Using} {Chemical}
  {Structures}: {Pillars} for {Success} in the {Real} {World}.
\newblock \emph{Chemical Research in Toxicology}, 38\penalty0 (5):\penalty0
  759--807, May 2025.
\newblock \doi{10.1021/acs.chemrestox.5c00033}.
\newblock URL \url{https://pubs.acs.org/doi/10.1021/acs.chemrestox.5c00033}.

\bibitem[{OECD}(2023)]{oecd_qsar_2023}
{OECD}.
\newblock \emph{({Q}){SAR} {Assessment} {Framework}: {Guidance} for the
  regulatory assessment of ({Quantitative}) {Structure} {Activity}
  {Relationship} models and predictions}.
\newblock {OECD} {Series} on {Testing} and {Assessment}. OECD, November 2023.
\newblock ISBN 978-92-64-95516-5.
\newblock \doi{10.1787/d96118f6-en}.
\newblock URL
  \url{https://www.oecd.org/en/publications/q-sar-assessment-framework-guidance-for-the-regulatory-assessment-of-quantitative-structure-activity-relationship-models-and-predictions_d96118f6-en.html}.

\bibitem[Groth et~al.(2026)Groth, Kümmerer, and Olsson]{groth_predicting_2026}
Sabrina Groth, Klaus Kümmerer, and Oliver Olsson.
\newblock Predicting the biodegradability of active pharmaceutical ingredients
  using freely available in silico models: new application area or impossible?
\newblock \emph{Sustainable Chemistry and Pharmacy}, 51:\penalty0 102387, June
  2026.
\newblock \doi{10.1016/j.scp.2026.102387}.
\newblock URL
  \url{https://linkinghub.elsevier.com/retrieve/pii/S2352554126000793}.

\bibitem[Mansouri et~al.(2013)Mansouri, Ringsted, Ballabio, Todeschini, and
  Consonni]{mansouri_quantitative_2013}
Kamel Mansouri, Tine Ringsted, Davide Ballabio, Roberto Todeschini, and Viviana
  Consonni.
\newblock Quantitative {Structure}–{Activity} {Relationship} {Models} for
  {Ready} {Biodegradability} of {Chemicals}.
\newblock \emph{Journal of Chemical Information and Modeling}, 53\penalty0
  (4):\penalty0 867--878, April 2013.
\newblock \doi{10.1021/ci4000213}.
\newblock URL \url{https://pubs.acs.org/doi/10.1021/ci4000213}.

\bibitem[Vorberg and Tetko(2014)]{vorberg_modeling_2014}
Susann Vorberg and Igor~V. Tetko.
\newblock Modeling the {Biodegradability} of {Chemical} {Compounds} {Using} the
  {Online} {CHEmical} {Modeling} {Environment} ({OCHEM}).
\newblock \emph{Molecular Informatics}, 33\penalty0 (1):\penalty0 73--85,
  January 2014.
\newblock \doi{10.1002/minf.201300030}.
\newblock URL \url{https://onlinelibrary.wiley.com/doi/10.1002/minf.201300030}.

\bibitem[Lunghini et~al.(2020)Lunghini, Marcou, Gantzer, Azam, Horvath,
  Van~Miert, and Varnek]{lunghini_modelling_2020}
F.~Lunghini, G.~Marcou, P.~Gantzer, P.~Azam, D.~Horvath, E.~Van~Miert, and
  A.~Varnek.
\newblock Modelling of ready biodegradability based on combined public and
  industrial data sources.
\newblock \emph{SAR and QSAR in Environmental Research}, 31\penalty0
  (3):\penalty0 171--186, March 2020.
\newblock \doi{10.1080/1062936X.2019.1697360}.
\newblock URL
  \url{https://www.tandfonline.com/doi/full/10.1080/1062936X.2019.1697360}.

\bibitem[Yang et~al.(2019)Yang, Swanson, Jin, Coley, Eiden, Gao, Guzman-Perez,
  Hopper, Kelley, Mathea, Palmer, Settels, Jaakkola, Jensen, and
  Barzilay]{yang_analyzing_2019}
Kevin Yang, Kyle Swanson, Wengong Jin, Connor Coley, Philipp Eiden, Hua Gao,
  Angel Guzman-Perez, Timothy Hopper, Brian Kelley, Miriam Mathea, Andrew
  Palmer, Volker Settels, Tommi Jaakkola, Klavs Jensen, and Regina Barzilay.
\newblock Analyzing {Learned} {Molecular} {Representations} for {Property}
  {Prediction}.
\newblock \emph{Journal of Chemical Information and Modeling}, 59\penalty0
  (8):\penalty0 3370--3388, August 2019.
\newblock \doi{10.1021/acs.jcim.9b00237}.
\newblock URL \url{https://pubs.acs.org/doi/10.1021/acs.jcim.9b00237}.

\bibitem[Heid et~al.(2024)Heid, Greenman, Chung, Li, Graff, Vermeire, Wu,
  Green, and McGill]{heid_chemprop_2024}
Esther Heid, Kevin~P. Greenman, Yunsie Chung, Shih-Cheng Li, David~E. Graff,
  Florence~H. Vermeire, Haoyang Wu, William~H. Green, and Charles~J. McGill.
\newblock Chemprop: A machine learning package for chemical property
  prediction.
\newblock \emph{Journal of Chemical Information and Modeling}, 64\penalty0
  (1):\penalty0 9--17, 2024.
\newblock \doi{10.1021/acs.jcim.3c01250}.

\bibitem[Gilmer et~al.(2017)Gilmer, Schoenholz, Riley, Vinyals, and
  Dahl]{gilmer_neural_2017}
Justin Gilmer, Samuel~S. Schoenholz, Patrick~F. Riley, Oriol Vinyals, and
  George~E. Dahl.
\newblock Neural {Message} {Passing} for {Quantum} {Chemistry}.
\newblock In Doina Precup and Yee~Whye Teh, editors, \emph{Proceedings of the
  34th {International} {Conference} on {Machine} {Learning}}, volume~70 of
  \emph{Proceedings of {Machine} {Learning} {Research}}, pages 1263--1272.
  PMLR, August 2017.
\newblock URL \url{https://proceedings.mlr.press/v70/gilmer17a.html}.

\bibitem[Dobbelaere et~al.(2024)Dobbelaere, Lengyel, Stevens, and
  Van~Geem]{dobbelaere_geometric_2024}
Maarten~R. Dobbelaere, István Lengyel, Christian~V. Stevens, and Kevin~M.
  Van~Geem.
\newblock Geometric deep learning for molecular property predictions with
  chemical accuracy across chemical space.
\newblock \emph{Journal of Cheminformatics}, 16\penalty0 (1):\penalty0 99,
  August 2024.
\newblock \doi{10.1186/s13321-024-00895-0}.
\newblock URL
  \url{https://jcheminf.biomedcentral.com/articles/10.1186/s13321-024-00895-0}.

\bibitem[Lee and Min(2022)]{lee_comparative_2022}
Myeonghun Lee and Kyoungmin Min.
\newblock A {Comparative} {Study} of the {Performance} for {Predicting}
  {Biodegradability} {Classification}: {The} {Quantitative}
  {Structure}–{Activity} {Relationship} {Model} vs the {Graph}
  {Convolutional} {Network}.
\newblock \emph{ACS Omega}, 7\penalty0 (4):\penalty0 3649--3655, February 2022.
\newblock \doi{10.1021/acsomega.1c06274}.
\newblock URL \url{https://pubs.acs.org/doi/10.1021/acsomega.1c06274}.

\bibitem[Vermeire and Green(2021)]{vermeire_transfer_2021}
Florence~H. Vermeire and William~H. Green.
\newblock Transfer learning for solvation free energies: From quantum chemistry
  to experiments.
\newblock \emph{Chemical Engineering Journal}, 418:\penalty0 129307, 2021.
\newblock \doi{10.1016/j.cej.2021.129307}.

\bibitem[Burns et~al.(2026)Burns, Zalte, Abreu, Sieg, Feldmann, Mathea, and
  Green]{burns_deep_2026}
Jackson~W. Burns, Akshat~Shirish Zalte, Charlles R.~A. Abreu, Jochen Sieg,
  Christian Feldmann, Miriam Mathea, and William~H. Green.
\newblock Deep learning foundation models for low-data regimes from classical
  molecular descriptors.
\newblock \emph{Journal of Chemical Information and Modeling}, 66\penalty0
  (17):\penalty0 10692--10701, 08 2026.
\newblock \doi{10.1021/acs.jcim.6c01546}.
\newblock URL \url{https://doi.org/10.1021/acs.jcim.6c01546}.

\bibitem[Choi et~al.(2025)Choi, Nam, Choi, and Jung]{choi_perspective_2025}
Junyoung Choi, Gunwook Nam, Jaesik Choi, and Yousung Jung.
\newblock A {Perspective} on {Foundation} {Models} in {Chemistry}.
\newblock \emph{JACS Au}, 5\penalty0 (4):\penalty0 1499--1518, April 2025.
\newblock \doi{10.1021/jacsau.4c01160}.
\newblock URL \url{https://pubs.acs.org/doi/10.1021/jacsau.4c01160}.

\bibitem[Jablonka et~al.(2024)Jablonka, Schwaller, Ortega-Guerrero, and
  Smit]{jablonka_leveraging_2024}
Kevin~Maik Jablonka, Philippe Schwaller, Andres Ortega-Guerrero, and Berend
  Smit.
\newblock Leveraging large language models for predictive chemistry.
\newblock \emph{Nature Machine Intelligence}, 6\penalty0 (2):\penalty0
  161--169, February 2024.
\newblock \doi{10.1038/s42256-023-00788-1}.
\newblock URL \url{https://www.nature.com/articles/s42256-023-00788-1}.

\bibitem[Armstrong et~al.(2026)Armstrong, Nguyen, Susanu, Gibberd, Neukomm,
  Strunden, Forster, Delattre, Teh, Rols, Federice, Leatherwood, Barnes,
  Dobbelaere, Wipf, Njardarson, Zhu, and
  Schwaller]{armstrong_strategy-first_2026}
Daniel Armstrong et~al.
\newblock Strategy-first synthesis planning for complex natural products.
\newblock arXiv:2608.07454, 2026.

\bibitem[Hinton et~al.(2015)Hinton, Vinyals, and Dean]{hinton_distilling_2015}
Geoffrey Hinton, Oriol Vinyals, and Jeff Dean.
\newblock Distilling the {Knowledge} in a {Neural} {Network}, March 2015.
\newblock URL \url{http://arxiv.org/abs/1503.02531}.
\newblock arXiv:1503.02531 [stat.ML].

\bibitem[Lacombe et~al.(2023)Lacombe, Gaut, He, Lüdeke, and
  Pistunova]{lacombe_extracting_2023}
Romain Lacombe, Andrew Gaut, Jeff He, David Lüdeke, and Kateryna Pistunova.
\newblock Extracting {Molecular} {Properties} from {Natural} {Language} with
  {Multimodal} {Contrastive} {Learning}, July 2023.
\newblock URL \url{http://arxiv.org/abs/2307.12996}.
\newblock arXiv:2307.12996 [cs.LG].

\bibitem[Zhang et~al.(2024)Zhang, Ren, Hou, Lv, and
  Zhang]{zhang_molecular_2024}
Tianyu Zhang, Yuxiang Ren, Chengbin Hou, Hairong Lv, and Xuegong Zhang.
\newblock Molecular graph representation learning integrating large language
  models with domain-specific small models, 2024.
\newblock URL \url{https://arxiv.org/abs/2408.10124v1}.
\newblock Preprint, version 1.

\bibitem[Zhu et~al.(2025)Zhu, Liu, Inae, and Jiang]{zhu_moltextnet_2025}
Yihan Zhu, Gang Liu, Eric Inae, and Meng Jiang.
\newblock {MolTextNet}: {A} {Two}-{Million} {Molecule}-{Text} {Dataset} for
  {Multimodal} {Molecular} {Learning}, May 2025.
\newblock URL \url{http://arxiv.org/abs/2506.00009}.
\newblock arXiv:2506.00009 [q-bio.BM].

\bibitem[Xiong et~al.(2026)Xiong, Wang, Huang, Qiu, Fang, Yang, Zhou, Liu,
  Zhang, and Zhang]{xiong_multi--uni_2026}
Zhankun Xiong, Ziyan Wang, Feng Huang, Minyao Qiu, Shuyan Fang, Liuqing Yang,
  Xionghui Zhou, Shichao Liu, Ping Zhang, and Wen Zhang.
\newblock Multi-to-uni modal knowledge transfer pre-training for molecular
  representation learning.
\newblock \emph{Nature Communications}, 17\penalty0 (1):\penalty0 3797,
  February 2026.
\newblock \doi{10.1038/s41467-026-69302-6}.
\newblock URL \url{https://www.nature.com/articles/s41467-026-69302-6}.

\bibitem[Segura et~al.(2026)Segura, Goumaz, Sin, Rankovi{\'c}, and
  Schwaller]{segura_bi-semantic_2026}
David~Ming Segura, Jeremy Goumaz, Joshua~W. Sin, Bojana Rankovi{\'c}, and
  Philippe Schwaller.
\newblock Bi-semantic {Chemical} {Embedder} for {Joint} {Representation}
  {Learning} of {SMILES} and {Natural} {Language}, 2026.
\newblock URL \url{http://arxiv.org/abs/2608.03855}.
\newblock arXiv:2608.03855 [cs.LG].

\bibitem[Olsson et~al.(2024)Olsson, Logunova, Suk, and
  Kümmerer]{olsson_experimental_2024}
Oliver Olsson, Evgenia Logunova, Morten Suk, and Klaus Kümmerer.
\newblock Experimental data on ready biodegradability, {OECD} 301d (closed
  bottle test), 2023, {V1}.
\newblock PubData Leuphana Repository, 2024.
\newblock URL \url{https://doi.org/10.48548/pubdata-77}.
\newblock Dataset, version 1.

\bibitem[Zdrazil et~al.(2024)Zdrazil, Felix, Hunter, Manners, Blackshaw,
  Corbett, {de Veij}, Ioannidis, Lopez, Mosquera, Magarinos, Bosc,
  et~al.]{zdrazil_chembl_2024}
Barbara Zdrazil, Eloy Felix, Fiona Hunter, Emma~J. Manners, James Blackshaw,
  Sybilla Corbett, Marleen {de Veij}, Harris Ioannidis, David~Mendez Lopez,
  Juan~F. Mosquera, Maria~Paula Magarinos, Nicolas Bosc, et~al.
\newblock The {ChEMBL} database in 2023: A drug discovery platform spanning
  multiple bioactivity data types and time periods.
\newblock \emph{Nucleic Acids Research}, 52\penalty0 (D1):\penalty0
  D1180--D1192, 2024.
\newblock \doi{10.1093/nar/gkad1004}.

\bibitem[Chandrasekhar et~al.(2025)Chandrasekhar, Rajan, Kanakam, Sharma,
  Wei{\ss}enborn, Schaub, and Steinbeck]{chandrasekhar_coconut_2025}
Venkata Chandrasekhar, Kohulan Rajan, Sri Ram~Sagar Kanakam, Nisha Sharma,
  Viktor Wei{\ss}enborn, Jonas Schaub, and Christoph Steinbeck.
\newblock {COCONUT} 2.0: A comprehensive overhaul and curation of the
  collection of open natural products database.
\newblock \emph{Nucleic Acids Research}, 53\penalty0 (D1):\penalty0 D634--D643,
  2025.
\newblock \doi{10.1093/nar/gkae1063}.

\bibitem[Grygorenko et~al.(2020)Grygorenko, Radchenko, Dziuba, Chuprina,
  Gubina, and Moroz]{grygorenko_generating_2020}
Oleksandr~O. Grygorenko, Dmytro~S. Radchenko, Igor Dziuba, Alexander Chuprina,
  Kateryna~E. Gubina, and Yurii~S. Moroz.
\newblock Generating multibillion chemical space of readily accessible
  screening compounds.
\newblock \emph{iScience}, 23\penalty0 (11):\penalty0 101681, 2020.
\newblock \doi{10.1016/j.isci.2020.101681}.

\bibitem[Landrum et~al.(2024)]{landrum_rdkit_2024}
Greg Landrum et~al.
\newblock {RDKit}: Open-source cheminformatics, 2024.
\newblock URL \url{https://www.rdkit.org}.

\bibitem[Bemis and Murcko(1996)]{bemis_properties_1996}
Guy~W. Bemis and Mark~A. Murcko.
\newblock The properties of known drugs. 1. {Molecular} frameworks.
\newblock \emph{Journal of Medicinal Chemistry}, 39\penalty0 (15):\penalty0
  2887--2893, 1996.
\newblock \doi{10.1021/jm9602928}.

\bibitem[Yin et~al.(2023)Yin, Lin, Tian, and Yan]{yin_prediction_2023}
Hongyan Yin, Cheng Lin, Yujia Tian, and Aixia Yan.
\newblock Prediction and {Structure}–{Activity} {Relationship} {Analysis} on
  {Ready} {Biodegradability} of {Chemical} {Using} {Machine} {Learning}
  {Method}.
\newblock \emph{Chemical Research in Toxicology}, 36\penalty0 (4):\penalty0
  617--629, April 2023.
\newblock \doi{10.1021/acs.chemrestox.2c00330}.
\newblock URL \url{https://pubs.acs.org/doi/10.1021/acs.chemrestox.2c00330}.

\bibitem[Rogers and Hahn(2010)]{rogers_extended-connectivity_2010}
David Rogers and Mathew Hahn.
\newblock Extended-connectivity fingerprints.
\newblock \emph{Journal of Chemical Information and Modeling}, 50\penalty0
  (5):\penalty0 742--754, 2010.
\newblock \doi{10.1021/ci100050t}.

\bibitem[Breiman(2001)]{breiman_random_2001}
Leo Breiman.
\newblock Random forests.
\newblock \emph{Machine Learning}, 45\penalty0 (1):\penalty0 5--32, 2001.
\newblock \doi{10.1023/A:1010933404324}.

\bibitem[Wang et~al.(2020)Wang, Wei, Dong, Bao, Yang, and
  Zhou]{wang_minilm_2020}
Wenhui Wang, Furu Wei, Li~Dong, Hangbo Bao, Nan Yang, and Ming Zhou.
\newblock {MiniLM}: Deep self-attention distillation for task-agnostic
  compression of pre-trained transformers.
\newblock In \emph{Advances in Neural Information Processing Systems},
  volume~33, pages 5776--5788. Curran Associates, Inc., 2020.

\bibitem[Wang et~al.(2022)Wang, Yang, Huang, Jiao, Yang, Jiang, Majumder, and
  Wei]{wang_text_2022}
Liang Wang, Nan Yang, Xiaolong Huang, Binxing Jiao, Linjun Yang, Daxin Jiang,
  Rangan Majumder, and Furu Wei.
\newblock Text embeddings by weakly-supervised contrastive pre-training.
\newblock arXiv:2212.03533, 2022.

\bibitem[Gupta et~al.(2022)Gupta, Zaki, Krishnan, and
  {Mausam}]{gupta_matscibert_2022}
Tanishq Gupta, Mohd Zaki, N.~M.~Anoop Krishnan, and {Mausam}.
\newblock {MatSciBERT}: A materials domain language model for text mining and
  information extraction.
\newblock \emph{npj Computational Materials}, 8:\penalty0 102, 2022.
\newblock \doi{10.1038/s41524-022-00784-w}.

\bibitem[Vaswani et~al.(2017)Vaswani, Shazeer, Parmar, Uszkoreit, Jones, Gomez,
  Kaiser, and Polosukhin]{vaswani_attention_2017}
Ashish Vaswani, Noam Shazeer, Niki Parmar, Jakob Uszkoreit, Llion Jones,
  Aidan~N. Gomez, {\L}ukasz Kaiser, and Illia Polosukhin.
\newblock Attention is all you need.
\newblock In \emph{Advances in Neural Information Processing Systems},
  volume~30. Curran Associates, Inc., 2017.

\bibitem[Zhang et~al.(2025)Zhang, Li, Long, Zhang, Lin, Yang, Xie, Yang, Liu,
  Lin, Huang, and Zhou]{zhang_qwen3_2025}
Yanzhao Zhang, Mingxin Li, Dingkun Long, Xin Zhang, Huan Lin, Baosong Yang,
  Pengjun Xie, An~Yang, Dayiheng Liu, Junyang Lin, Fei Huang, and Jingren Zhou.
\newblock Qwen3 {Embedding}: {Advancing} {Text} {Embedding} and {Reranking}
  {Through} {Foundation} {Models}, 2025.
\newblock URL \url{http://arxiv.org/abs/2506.05176}.
\newblock arXiv:2506.05176 [cs.CL].

\bibitem[Akiba et~al.(2019)Akiba, Sano, Yanase, Ohta, and
  Koyama]{akiba_optuna_2019}
Takuya Akiba, Shotaro Sano, Toshihiko Yanase, Takeru Ohta, and Masanori Koyama.
\newblock Optuna: A next-generation hyperparameter optimization framework.
\newblock In \emph{Proceedings of the 25th {ACM} {SIGKDD} International
  Conference on Knowledge Discovery \& Data Mining}, pages 2623--2631, 2019.
\newblock \doi{10.1145/3292500.3330701}.

\bibitem[Chicco and Jurman(2020)]{chicco_advantages_2020}
Davide Chicco and Giuseppe Jurman.
\newblock The advantages of the {Matthews} correlation coefficient ({MCC}) over
  {F1} score and accuracy in binary classification evaluation.
\newblock \emph{BMC Genomics}, 21:\penalty0 6, 2020.
\newblock \doi{10.1186/s12864-019-6413-7}.

\bibitem[Platt(1999)]{platt_probabilistic_1999}
John~C. Platt.
\newblock Probabilistic outputs for support vector machines and comparisons to
  regularized likelihood methods.
\newblock In Alexander~J. Smola, Peter Bartlett, Bernhard Sch{\"o}lkopf, and
  Dale Schuurmans, editors, \emph{Advances in Large Margin Classifiers}, pages
  61--74. MIT Press, Cambridge, MA, 1999.

\bibitem[Guo et~al.(2017)Guo, Pleiss, Sun, and
  Weinberger]{guo_calibration_2017}
Chuan Guo, Geoff Pleiss, Yu~Sun, and Kilian~Q. Weinberger.
\newblock On calibration of modern neural networks.
\newblock In Doina Precup and Yee~Whye Teh, editors, \emph{Proceedings of the
  34th {International} {Conference} on {Machine} {Learning}}, volume~70 of
  \emph{Proceedings of {Machine} {Learning} {Research}}, pages 1321--1330.
  PMLR, August 2017.
\newblock URL \url{https://proceedings.mlr.press/v70/guo17a.html}.

\bibitem[Tunkel et~al.(2000)Tunkel, Howard, Boethling, Stiteler, and
  Loonen]{tunkel_predicting_2000}
Jay Tunkel, Philip~H. Howard, Robert~S. Boethling, William Stiteler, and Helene
  Loonen.
\newblock Predicting ready biodegradability in the {{Japanese Ministry}} of
  {{International Trade}} and {{Industry}} test.
\newblock \emph{Environmental Toxicology and Chemistry}, 19\penalty0
  (10):\penalty0 2478--2485, 2000.
\newblock \doi{10.1002/etc.5620191013}.

\bibitem[Pizzo et~al.(2013)Pizzo, Lombardo, Manganaro, and
  Benfenati]{pizzo_silico_2013}
Fabiola Pizzo, Anna Lombardo, Alberto Manganaro, and Emilio Benfenati.
\newblock In silico models for predicting ready biodegradability under
  {{REACH}}: {{A}} comparative study.
\newblock \emph{Science of The Total Environment}, 463-464:\penalty0 161--168,
  2013.
\newblock \doi{10.1016/j.scitotenv.2013.05.060}.

\bibitem[Mansouri et~al.(2018)Mansouri, Grulke, Judson, and
  Williams]{mansouri_opera_2018}
Kamel Mansouri, Chris~M. Grulke, Richard~S. Judson, and Antony~J. Williams.
\newblock {OPERA} models for predicting physicochemical properties and
  environmental fate endpoints.
\newblock \emph{Journal of Cheminformatics}, 10\penalty0 (1):\penalty0 10,
  December 2018.
\newblock \doi{10.1186/s13321-018-0263-1}.
\newblock URL
  \url{https://jcheminf.biomedcentral.com/articles/10.1186/s13321-018-0263-1}.

\bibitem[Patlewicz et~al.(2008)Patlewicz, Jeliazkova, Safford, Worth, and
  Aleksiev]{patlewicz_evaluation_2008}
G.~Patlewicz, N.~Jeliazkova, R.~J. Safford, A.~P. Worth, and B.~Aleksiev.
\newblock An evaluation of the implementation of the {{Cramer}} classification
  scheme in the {{Toxtree}} software.
\newblock \emph{SAR and QSAR in Environmental Research}, 19\penalty0
  (5-6):\penalty0 495--524, 2008.
\newblock \doi{10.1080/10629360802083871}.

\bibitem[Probst and Reymond(2020)]{probst_visualization_2020}
Daniel Probst and Jean-Louis Reymond.
\newblock Visualization of very large high-dimensional data sets as minimum
  spanning trees.
\newblock \emph{Journal of Cheminformatics}, 12:\penalty0 12, 2020.
\newblock \doi{10.1186/s13321-020-0416-x}.

\bibitem[Flores~Sep{\'u}lveda et~al.(2026)Flores~Sep{\'u}lveda, Boneschansker,
  Probst, and Reymond]{flores_sepulveda_proteins_2026}
Alejandro Flores~Sep{\'u}lveda, Maarten Boneschansker, Daniel Probst, and
  Jean-Louis Reymond.
\newblock From {Proteins} and {Molecules} to {Cats} and {Dogs}: {Visualization}
  as {Scalable} {Minimum} {Spanning} {Trees}, 2026.
\newblock URL \url{https://doi.org/10.26434/chemrxiv.15008307/v1}.
\newblock ChemRxiv preprint.

\bibitem[Paszke et~al.(2019)Paszke, Gross, Massa, Lerer, Bradbury, Chanan,
  Killeen, Lin, Gimelshein, Antiga, Desmaison, Kopf, Yang, DeVito, Raison,
  Tejani, Chilamkurthy, Steiner, Fang, Bai, and Chintala]{paszke_pytorch_2019}
Adam Paszke et~al.
\newblock {{PyTorch}}: {{An}} imperative style, high-performance deep learning
  library.
\newblock In \emph{Advances in Neural Information Processing Systems},
  volume~32. Curran Associates, Inc., 2019.

\bibitem[Pedregosa et~al.(2011)Pedregosa, Varoquaux, Gramfort, Michel, Thirion,
  Grisel, Blondel, Prettenhofer, Weiss, Dubourg, Vanderplas, Passos,
  Cournapeau, Brucher, Perrot, and Duchesnay]{pedregosa_scikit-learn_2011}
Fabian Pedregosa et~al.
\newblock Scikit-learn: {{Machine}} learning in {{Python}}.
\newblock \emph{Journal of Machine Learning Research}, 12:\penalty0 2825--2830,
  2011.

\bibitem[Reimers and Gurevych(2019)]{reimers_sentence-bert_2019}
Nils Reimers and Iryna Gurevych.
\newblock Sentence-{BERT}: Sentence embeddings using {Siamese} {BERT}-networks.
\newblock In \emph{Proceedings of the 2019 Conference on Empirical Methods in
  Natural Language Processing and the 9th International Joint Conference on
  Natural Language Processing ({EMNLP}-{IJCNLP})}, pages 3980--3990, 2019.
\newblock \doi{10.18653/v1/D19-1410}.

\bibitem[Boethling et~al.(2007)Boethling, Sommer, and
  DiFiore]{boethling_designing_2007}
Robert~S. Boethling, Elizabeth Sommer, and David DiFiore.
\newblock Designing small molecules for biodegradability.
\newblock \emph{Chemical Reviews}, 107\penalty0 (6):\penalty0 2207--2227, 2007.
\newblock \doi{10.1021/cr050952t}.

\bibitem[Bading et~al.(2025)Bading, Griffing, Olsson, Harris, Scher, Sakurai,
  Overcash, and Kümmerer]{bading_assessments_2025}
Mila Bading, Evan Griffing, Oliver Olsson, Jake Harris, Jochen Scher, Atsushi
  Sakurai, Michael Overcash, and Klaus Kümmerer.
\newblock Assessments of life cycle and biodegradation properties uncovered
  distinct profiles of pharmaceutical excipients guiding selection for drug
  formulations.
\newblock \emph{Green Chemistry}, 27\penalty0 (48):\penalty0 15568--15581,
  2025.
\newblock \doi{10.1039/d5gc02518d}.
\newblock URL \url{https://doi.org/10.1039/d5gc02518d}.

\bibitem[Puhlmann et~al.(2021)Puhlmann, Mols, Olsson, Slootweg, and
  Kümmerer]{puhlmann_towards_2021}
Neele Puhlmann, Renate Mols, Oliver Olsson, J.~Chris Slootweg, and Klaus
  Kümmerer.
\newblock Towards the design of active pharmaceutical ingredients mineralizing
  readily in the environment.
\newblock \emph{Green Chemistry}, 23\penalty0 (14):\penalty0 5006--5023, 2021.
\newblock \doi{10.1039/D1GC01048D}.
\newblock URL \url{https://pubs.rsc.org/gc/article/23/14/5006-5023/729433}.

\bibitem[Leder et~al.(2021)Leder, Suk, Lorenz, Rastogi, Peifer, Kietzmann,
  Jonas, Buck, Pahl, and K{\"u}mmerer]{leder_reducing_2021}
Christoph Leder, Morten Suk, Stefanie Lorenz, Tushar Rastogi, Christian Peifer,
  Manfred Kietzmann, Daniel Jonas, Marion Buck, Axel Pahl, and Klaus
  K{\"u}mmerer.
\newblock Reducing environmental pollution by antibiotics through design for
  environmental degradation.
\newblock \emph{ACS Sustainable Chemistry \& Engineering}, 9\penalty0
  (28):\penalty0 9358--9368, 2021.
\newblock \doi{10.1021/acssuschemeng.1c02243}.

\end{thebibliography}
